\documentclass{article}
\usepackage[T1]{fontenc}
\usepackage[margin=2.8cm]{geometry}
\usepackage{graphicx}
\usepackage{picinpar}
\usepackage{subcaption}
\usepackage{xcolor}
\usepackage{colortbl}
\usepackage{booktabs}
\usepackage{multirow}
\usepackage{soul}
\usepackage{enumerate}
\usepackage{adjustbox}           

\usepackage{tikz}
\usetikzlibrary{arrows.meta, backgrounds}
\usepackage{amsmath}
\usepackage{amssymb}
\usepackage{algorithm}
\usepackage{algpseudocode}

\usepackage{hyperref}            
\usepackage{cleveref}            
\usepackage{kpfonts}             
\usepackage{natbib}              
\usepackage{tcolorbox}           
\tcbuselibrary{breakable}        
\usepackage{fontawesome5}        
\usepackage{xspace}              
\usepackage{microtype}           

\usepackage[]{authblk}
\usepackage{fancyhdr}
\fancypagestyle{firstpage}{%
  \fancyhead[L]{\raisebox{0.05\height}{\hypersetup{hidelinks}\href{https://www.olaresearch.org/}{\includegraphics[height=1.2em]{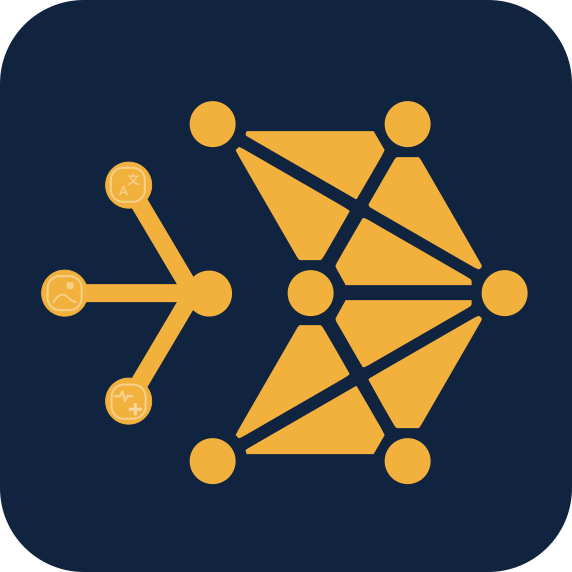}}}~Preprint}%
  \fancyhead[R]{\raisebox{0.05\height}{\hypersetup{hidelinks}\href{https://www.ellisinstitute.fi}{\usebox{\ellislogo}}}}%
}

\newsavebox{\ellislogo}
\sbox{\ellislogo}{\includegraphics[height=1em]{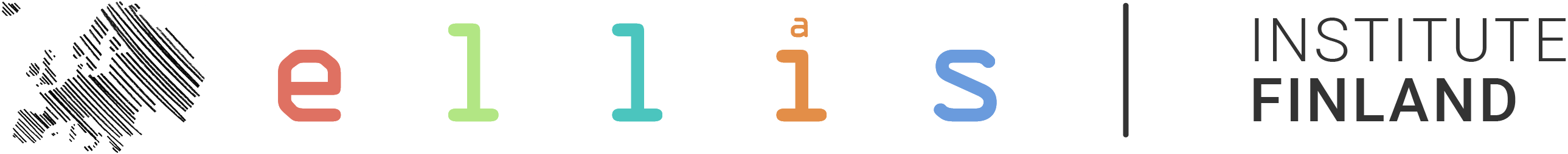}}

\setcitestyle{round, elide, numbers}
\definecolor{colornavy}{HTML}{1B365D}      
\definecolor{coloramber}{HTML}{E0913A}     
\definecolor{colorviolet}{HTML}{8B5DCB}    
\definecolor{colormint}{HTML}{004A43}      
\definecolor{colorblue}{HTML}{1D70B8}      
\definecolor{colorforest}{HTML}{194D33}    
\definecolor{colorsage}{HTML}{5F8575}      
\definecolor{colorburgundy}{HTML}{800020}   
\definecolor{colorcrimson}{HTML}{B30D26}   
\definecolor{colorcoral}{HTML}{E07A5F}     
\definecolor{colorindigo}{HTML}{3F51B5}    
\definecolor{colorplum}{HTML}{5C2D50}      
\definecolor{colorslate}{HTML}{475569}     

\hypersetup{
  colorlinks=false,
  pdfborder={0 0 1},
  linkbordercolor=colornavy,  
  citebordercolor=colorforest, 
  urlbordercolor=colorblue     
}

\newcommand{\furl}[1]{\footnote{\url{http://#1}}}
\newcommand{\method}{\textsc{STAGER}\xspace}
\newcommand{\methodfull}{Student-state Training with Aligned Guidance for Evidence-Grounded Reasoning\xspace}

\newcommand{\meansd}[2]{\mbox{#1{\scriptsize\mdseries\color{black!55}(#2)}}}

\renewenvironment{abstract}{%
  \begin{tcolorbox}[
    colback=colornavy!4,
    colframe=colornavy,
    leftrule=4pt,
    rightrule=0.5pt,
    toprule=0.5pt,
    bottomrule=0.5pt,
    arc=3pt,
    boxsep=5pt,
    left=12pt,
    right=12pt,
    top=10pt,
    bottom=10pt,
    title=\textbf{Abstract},
    coltitle=colormint,
    attach title to upper,
    after title={\par\medskip}
  ]%
}{%
  \medskip{\color{colornavy}\hrule height 0.5pt}\medskip
  \small\noindent
  {\hypersetup{hidelinks}%
  \begin{tabular}{@{}l@{\hspace{0.5em}}l@{}}
    \makebox[1.15em][c]{\textcolor{colormint}{\faGlobe}} & \textbf{Project Page:} \href{https://olaresearch.github.io/STAGER}{\textit{olaresearch.org/STAGER}} \\
    \makebox[1.15em][c]{\textcolor{colormint}{\faGithub}} & \textbf{GitHub Code:} \href{https://github.com/OLAResearch/STAGER}{\textit{github.com/OLAResearch/STAGER}} \\
    \makebox[1.15em][c]{\raisebox{-0.12\height}{\includegraphics[height=1.2em]{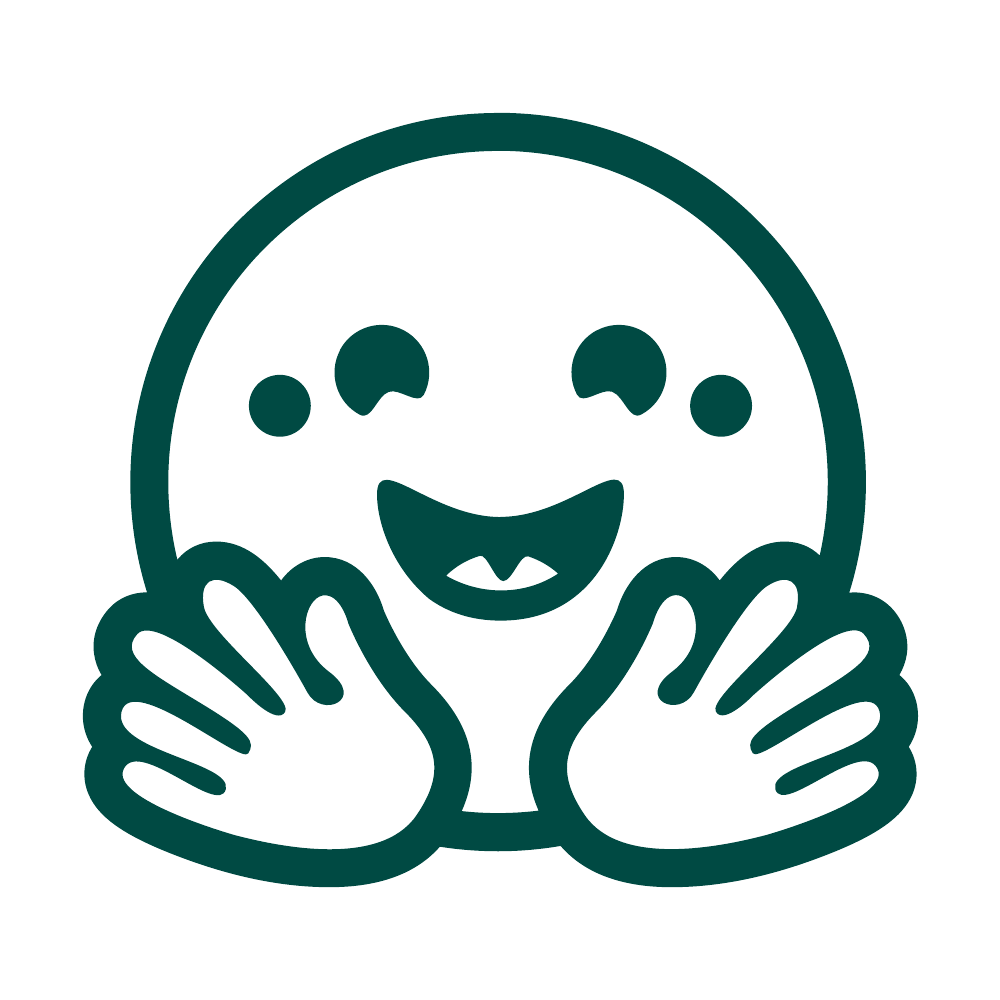}}} & \textbf{HuggingFace Models:} \href{https://huggingface.co/collections/OLAResearchX/stager}{\textit{hf.co/collections/OLAResearchX/stager}}
  \end{tabular}%
  }
  \end{tcolorbox}%
}

\title{Learning Along the Way: Student-State Supervision for Interactive Gigapixel Pathology Image Reasoning}

\author[$\dagger$]{Yicong Wu}
\author[$\S$,$\dag$]{Mingyuan Li}
\author[$\P$]{Hans Moen}
\author[$\S$,$\dag$]{Shaoxiong Ji}
\affil[ ]{\textsuperscript{$\dag$}University of Turku,\quad\textsuperscript{$\S$}ELLIS Institute Finland,\quad\textsuperscript{$\P$}Aalborg University}
\affil[ ]{\textit{Emails:~\{yicowu,~mingyuan.li,~shaoxiong.ji\}@utu.fi,~hmoen@dcm.aau.dk}}

\date{}

\begin{document}

\maketitle
\thispagestyle{firstpage}

\begin{abstract}
Interactive reasoning over gigapixel whole-slide images (WSIs) requires agents to seek visual evidence across vast regions and make decisions through multiple interactions. Training such agents is challenging, as coordinate-based navigation requires models to jointly handle spatial localization and diagnostic reasoning, with localization errors potentially affecting subsequent decisions. Meanwhile, teacher-trajectory imitation provides limited supervision for the states students encounter. We introduce \method (\methodfull), a student-state-aligned training framework that decouples spatial retrieval from agent reasoning through a frozen vision-language retriever. Rather than imitating complete teacher trajectories, \method provides guidance from a stronger teacher at student-visited states, followed by outcome-based reinforcement learning. Across five WSI tasks, STAGER's student-state supervision outperforms teacher-trajectory imitation on both 9B and 4B agents. With subsequent GRPO refinement, STAGER achieves up to 44.77\% Macro accuracy for a 9B agent (vs. 35.25\% untuned), comparable to an unadapted 35B agent (44.99\%) under the same retrieval interface. Behavioral and fixed-evidence analyses further suggest that these gains extend beyond evidence selection to more effective reasoning and decision-making from visual observations.

\end{abstract}

\section{Introduction}
\label{sec:intro}

Whole-slide images (WSIs) capture tissue morphology at gigapixel resolution, posing substantial challenges for multimodal visual reasoning. Recent vision--language models (VLMs) have enabled pathology question answering and diagnostic reasoning over image patches and whole-slide representations \citep{sun2024pathgen,chen2025slidechat,sellergren2026medgemma15}. However, directly processing gigapixel WSIs is computationally challenging, while relying on compressed representations or predefined regions risks missing critical diagnostic evidence. Interactive agents offer a promising alternative by selectively exploring high-resolution regions and refining their predictions as new evidence becomes available \citep{buckley2025giant,chen2025pathagent,wong2026beacon}. Yet access to high-resolution evidence alone does not guarantee effective exploration. Agents must learn what evidence to seek, how to integrate new observations into their reasoning, and when to stop. Meeting these demands calls for training interaction policies rather than relying solely on pretrained VLMs.

Training such agents presents two key challenges. First, coordinate-based navigation requires VLMs to translate diagnostic reasoning into precise spatial actions, where localization errors can mislead subsequent observations and decisions. While recent VLM research has explored specialized training strategies to improve spatial grounding \citep{zhan2026scaling,jiang2025detect}, EviPathBench \citep{liao2026evipathbench} highlights the gap between recognizing pathological features and locating them within WSIs. To avoid jointly learning spatial navigation and diagnostic reasoning, we adopt a decoupled evidence-acquisition interface, where a frozen pathology vision language retriever maps semantic requests to high-resolution patches. This allows the agent to focus on what evidence to seek and how to use the retrieved observations, without explicitly predicting crop coordinates.

Second, decoupling spatial retrieval does not resolve the fundamental challenge of learning interactive policies, where an agent's decisions shape its subsequent observations. Imitating successful teacher trajectories offers a straightforward training strategy \citep{liu2026structuredagent}, but such demonstrations only cover states visited by the teacher, leaving student-induced interaction states underrepresented \citep{li2026dagger}. This mismatch is particularly consequential in interactive WSI reasoning, where even a single different evidence request can expose the student to a different visual observation, altering its reasoning context and subsequent decisions. Such deviations can accumulate over multiple interactions, making it difficult for the student to recover from earlier mistakes and potentially leading to repetitive exploration or incorrect conclusions. Effective training must therefore account for the interaction states encountered by the student during its own exploration.

Motivated by these challenges, we introduce \method (\methodfull), a student-state-aligned training framework for interactive gigapixel image reasoning. Instead of distilling teacher behavior along teacher-generated trajectories, \method transfers teacher guidance to student-visited multimodal states, enabling agents to learn evidence-seeking and reasoning policies from their own interaction histories, and further refining the policy through outcome-based reinforcement learning. Our main contributions are summarized as follows:
\begin{enumerate}
    \item \textbf{Student-state-aligned guidance.}
    We introduce a training framework that aligns teacher supervision with the multimodal states induced by a student's own evidence-seeking decisions. Unlike teacher-trajectory imitation, \method provides guidance on student-acquired visual evidence and improves interactive reasoning across student backbones.

    \item \textbf{Decoupled evidence acquisition.}
     We establish a semantic evidence-request interface that separates what evidence to seek from where to retrieve it, enabling agents to learn interactive reasoning policies without explicit coordinate prediction.

    \item \textbf{Understanding evidence-conditioned policy learning.}
    We reveal how student-state supervision better preserves correct predictions while correcting errors, and demonstrate that its benefits extend beyond evidence selection to evidence-conditioned decision-making.

\end{enumerate}

\section{Related work}
\label{sec:related}

\subsection{Vision--language models for WSI}

Pathology vision--language models have advanced from learning image--text representations to supporting more complex visual reasoning tasks. Early models such as PLIP \citep{huang2023plip} and CONCH \citep{lu2024conch} learn aligned representations that enable pathology image recognition and cross-modal retrieval. More recent models extend these capabilities toward pathology question answering and WSI-level understanding. PathGen-LLaVA \citep{sun2024pathgen} and MedGemma \citep{sellergren2026medgemma15} support a broad range of pathology tasks, while SlideChat \citep{chen2025slidechat} integrates patch-level and slide-level features to enable reasoning over entire WSIs. However, these models rely on fixed visual inputs, limiting their ability to acquire additional evidence during reasoning.

\subsection{Interactive evidence acquisition in gigapixel images}

Interactive WSI agents offer an alternative by dynamically acquiring visual evidence during reasoning. One approach is coordinate-based navigation, where agents explore high-resolution regions through explicit spatial actions. GIANT uses a general-purpose MLLM to predict cropping coordinates directly \citep{buckley2025giant}. However, reliable spatial grounding remains challenging, as highlighted by EviPathBench \citep{liao2026evipathbench}. To improve navigation, AdaptivePath trains a dedicated navigator using pathologist-reviewed region annotations \citep{chen2026adaptivepath}, while Pathology-CoT leverages expert viewing trajectories and diagnostic rationales \citep{wang2026pathologycot}. These approaches strengthen spatial exploration, but often rely on powerful proprietary MLLMs or costly expert supervision.

Another approach is tool-mediated evidence acquisition, which leverages specialized components to guide visual exploration. PathAgent \citep{chen2025pathagent} uses a CLIP-based navigator to retrieve relevant regions for iterative analysis, PathNavigate \citep{yang2026pathnavigate} combines slide-specific visual memory with PLIP-based semantic retrieval, and BEACON \citep{wong2026beacon} selects evidence by maximizing expected information gain. While these approaches improve evidence acquisition, how to effectively train agents on their evolving visual interaction states remains less explored.

\subsection{Learning interactive policies from teachers}

Knowledge distillation and trajectory imitation provide common strategies for training interactive agents by transferring reasoning and tool-use capabilities from stronger teachers to smaller agents \citep{liu2026structuredagent}. However, learning solely from teacher-generated demonstrations leaves students vulnerable to distribution shift when their own decisions lead to unfamiliar interaction states. Learner-conditioned approaches, including DAgger-style imitation learning \citep{ross2011dagger,li2026dagger} and on-policy distillation \citep{agarwal2024gkd,ye2026opcd,sun2026sopd}, mitigate this mismatch by incorporating student-generated states or outputs into training.

In interactive visual reasoning, this challenge extends beyond textual trajectories: an agent's actions determine not only its subsequent reasoning history but also the visual evidence available for future decisions. During gigapixel WSI exploration, even small deviations in evidence requests can expose students to different high-resolution observations, yielding evolving multimodal states that are poorly covered by static teacher demonstrations. While learner-conditioned training provides a general foundation, learning interaction policies over these evolving multimodal states remains less explored. Building on this foundation, \method aligns teacher guidance with student-visited multimodal states, enabling agents to improve evidence-seeking and reasoning through interaction.

\begin{figure}[tbp]
    \centering
    \includegraphics[width=\textwidth]{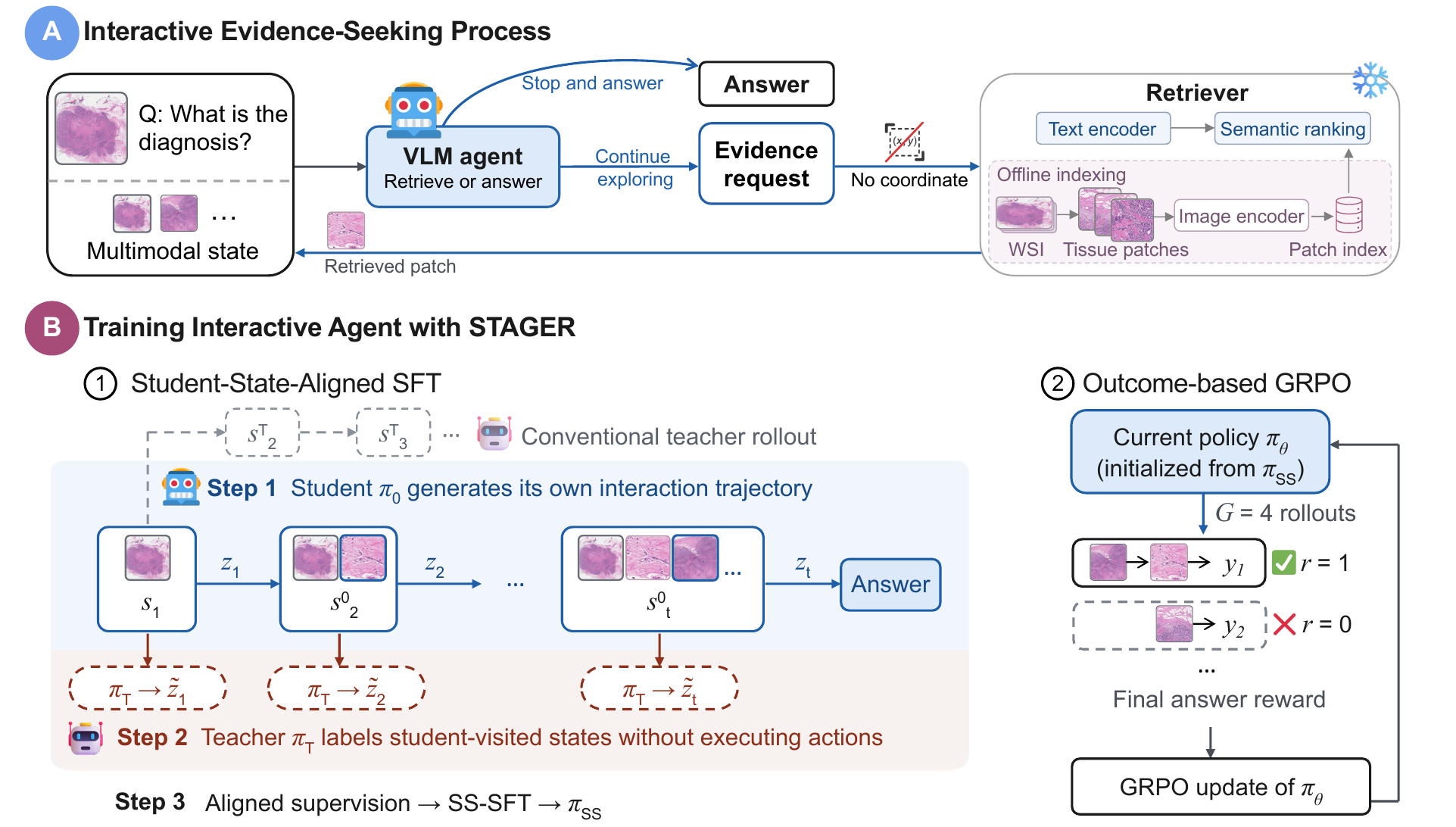}
    \caption{Overview of the \method framework for interactive WSI reasoning. (A) A VLM agent iteratively requests visual evidence via a frozen semantic retriever without coordinate prediction. The retriever indexes WSI tissue patches offline and ranks them against evidence requests, returning relevant patches to update the agent's multimodal state until it decides to answer. (B) \method trains the agent in two stages. First, student-state-aligned SFT uses teacher guidance to supervise student-generated trajectories at student-visited states without executing teacher actions. The resulting policy is then refined through GRPO using outcome-based rewards.
    }
    \label{fig:teaser}
\end{figure}

\section{Method}
\label{sec:method}

We formulate interactive WSI reasoning as a sequence of evidence-seeking decisions. As illustrated in
Figure~\ref{fig:teaser}, an agent begins with a low-resolution slide overview and iteratively requests additional visual evidence or generates a final answer. A frozen pathology vision–language retriever maps semantic evidence requests to high-resolution image patches, decoupling spatial localization from sequential decision-making. Building on this interface, \method trains the agent with teacher guidance conditioned on student-visited interaction states, rather than directly imitating complete teacher-generated trajectories. The learned policy can be further refined through outcome-based reinforcement learning.

\subsection{Interaction state and decisions}

An instance is $x=(W,q)$, with WSI $W$ and slide-level question $q$.
The agent first sees a thumbnail $o_0$; the full-resolution WSI remains in
the environment. At decision turn $t$, its observable multimodal state is
\begin{equation}
 s_t=(q,o_0,z_{1:t-1},o_{1:t-1}),
 \label{eq:state}
\end{equation}
where each $o_i$ is a patch returned after a retrieval action and $z_i$ is
the previous structured assistant response. The policy emits
\begin{equation}
\begin{split}
  z_t &= (h_t, e_t, a_t, y_t) \sim \pi_\theta(\cdot \mid s_t), \\
  a_t &\in \{\texttt{retrieve}, \texttt{answer}\},
\end{split}
\label{eq:policy}
\end{equation}
where $h_t$ records its evidence-conditioned interpretation, $e_t$ specifies
missing diagnostic evidence, and $a_t$ chooses whether to retrieve additional evidence or
answer. For \texttt{retrieve}, $y_t$ is null; for \texttt{answer},
$e_t$ is null and $y_t$ contains the final prediction. Only \texttt{retrieve} gets a new image; while \texttt{answer} terminates the
interaction. The horizon is 20 decision turns; absent or invalid final
answers are scored incorrect. Crucially, each retrieval decision changes the visual observations available at subsequent turns, making the agent's interaction-state distribution dependent on its own policy.

\subsection{Tool-mediated evidence acquisition}
\label{sec:tool_evidence_acq}
To enable evidence seeking without explicit coordinate prediction, we decouple semantic evidence requests from spatial retrieval through a frozen vision--language retriever $\mathcal{R}$. For each WSI $W$, tissue segmentation identifies a set of candidate patches $\mathcal{P}(W)=\{p_i\}_{i=1}^{N}$. A frozen image encoder $f_I$ precomputes normalized embeddings $v_i=f_I(p_i)/\|f_I(p_i)\|_2$ for these candidates.

At each retrieval turn  $t$, the agent formulates a natural-language evidence request $e_t$ describing the visual information needed for its current reasoning. The request is concatenated with the option-free question stem $q^\circ$ and encoded using a frozen text encoder $f_T$. Candidate patches are ranked by cosine similarity:
\begin{equation}
 u_t=\frac{f_T(q^\circ\Vert e_t)}{\|f_T(q^\circ\Vert e_t)\|_2},\qquad
 r_i^t=v_i^\top u_t.
 \label{eq:evidence-score}
\end{equation}

The retriever $\mathcal{R}$ returns the highest-scoring previously unvisited patch as the next visual observation $o_t$. Previously visited patches are excluded to avoid redundant inspection.
If no unvisited candidate remains in the candidate pool, the agent is prompted
to answer using the evidence already collected.

This interface allows the agent to control what evidence to seek through natural-language requests, while a frozen retriever handles where to obtain it. By separating spatial retrieval from sequential decision-making, the agent can focus on learning when to request additional evidence, how to interpret the retrieved observations, and when to produce a final answer.

\subsection{Student-state-aligned guidance}

Conventional teacher-trajectory (TT) SFT imitates responses from teacher-generated interactions, but supervises only teacher-visited states. In interactive WSI reasoning, different evidence requests lead to different visual observations, causing student-generated histories to diverge from teacher demonstrations. Consequently, the student may encounter unseen states where TT fails to provide supervision.

To address this mismatch, \method adopts student-state (SS) supervision, aligning teacher guidance with student-visited states. We refer to the resulting policies as STAGER (SFT) and STAGER (SFT + GRPO), abbreviated as SS-SFT and SS-SFT + GRPO when compared with their teacher-trajectory counterparts, TT-SFT and TT-SFT + GRPO. Let $\pi_T$ and $\pi_0$ denote the teacher and initial student policies, with trajectories $\tau^T$ and $\tau^0$, respectively. The two supervision strategies differ in their state sources:
\begin{equation}
\begin{aligned}
\mathcal{D}_{\mathrm{TT}}
&= \{(s_t^T,z_t^T) \mid s_t^T \in \tau^T\},\\
\mathcal{D}_{\mathrm{SS}}
&= \{(s_t^0,\tilde{z}_t) \mid s_t^0 \in \tau^0,\,
\tilde{z}_t \sim \pi_T(\cdot \mid s_t^0)\}.
\end{aligned}
\label{eq:supervision}
\end{equation}
Here, $s_t^T$ and $s_t^0$ are states visited
by the teacher and student, respectively; $z_t^T$ is the teacher's original
response, $\tilde{z}_t$ is generated by the
teacher at a student-visited state. From a policy-distillation perspective, TT and SS differ in the state distributions receiving teacher supervision: $d_{\pi_T}$ and $d_{\pi_0}$, respectively, where $d_\pi$ denotes the multimodal state-visitation distribution induced by policy $\pi$.

Specifically, we collect complete, deterministic trajectories from the unadapted student $\pi_0$. At each valid pre-action state, the teacher provides a response conditioned on the student's accumulated reasoning history and visual observations. Teacher actions are never executed; subsequent states remain determined by the original student rollout, including its imperfect decisions. This one-pass offline procedure provides supervision grounded in the evidence the student actually encountered, rather than replacing its history with an idealized teacher trajectory.

We distill the teacher's state-conditioned responses into the student using the following completion-level objective:
\begin{equation}
\mathcal{L}_{\mathrm{SS}}(\theta)
= -\mathbb{E}_{(s,\tilde{z})\sim\mathcal{D}_{\mathrm{SS}}}
\left[
\frac{1}{|\tilde{z}|}
\sum_k \log \pi_\theta(\tilde{z}_k \mid s,\tilde{z}_{<k})
\right].
\label{eq:sst_loss}
\end{equation}
The loss covers the structured assistant completion while masking the multimodal prompt.

\subsection{Outcome-based policy refinement}

While SFT provides teacher supervision at individual interaction states, it does not directly optimize the outcome of a complete evidence-seeking trajectory. We therefore further refine the SFT policy using Group Relative Policy Optimization (GRPO)~\citep{shao2024deepseekmath}. For each case, we sample $G=4$ interaction trajectories and assign a binary reward based on final answer correctness:
\begin{equation}
 r_j=\mathbf{1}[\operatorname{extract}(y_j)=y^*],\qquad
 A_j=\frac{r_j-\bar r}{\sigma_r+\epsilon},
 \label{eq:terminal-reward}
\end{equation}
where $y^*$ is the ground-truth answer, and $\bar{r}$ and $\sigma_r$ denote the mean and standard deviation of rewards within the group. All-correct or
all-wrong groups have zero advantage and remain in the batch without refill.

The trajectory-level advantage is applied to all generated assistant tokens, including reasoning, evidence requests, actions, and final answers. We use the standard GRPO clipped objective with a KL penalty ($\beta=0.005$) against the frozen SFT reference policy and clipping parameter $\epsilon_c=0.2$. The same refinement procedure is applied to both TT-SFT and SS-SFT initializations.

\begin{algorithm}[t]
\caption{STAGER Training}
\label{alg:stager}
\begin{algorithmic}[1]
\Require Training set $\mathcal{X}$, student $\pi_0$,
teacher $\pi_T$, frozen semantic patch retriever $\mathcal{R}$ (Sec.~\ref{sec:tool_evidence_acq})
\Ensure Trained policies $\pi_{\mathrm{SS}}$,
$\pi_{\mathrm{SS+GRPO}}$
\State $\mathcal{D}_{\mathrm{SS}} \gets \emptyset$
\For{each $(W,q,y^*) \in \mathcal{X}$}
    \State $\tau^0 \gets
    \operatorname{Rollout}(\pi_0,W,q;\mathcal{R})$
    \For{each valid pre-action state $s_t^0 \in \tau^0$}
        \State $\tilde{z}_t \sim \pi_T(\cdot \mid s_t^0)$
        \Comment{Label only}
        \State $\mathcal{D}_{\mathrm{SS}} \gets
        \mathcal{D}_{\mathrm{SS}} \cup
        \{(s_t^0,\tilde{z}_t)\}$
    \EndFor
\EndFor

\State $\pi_{\mathrm{SS}} \gets
\operatorname{SFT}(\pi_0,\mathcal{D}_{\mathrm{SS}})$
\State $\pi_{\mathrm{SS+GRPO}} \gets
\operatorname{GRPO}(\pi_{\mathrm{SS}},\mathcal{X};\mathcal{R})$
\State \Return $\pi_{\mathrm{SS}},\pi_{\mathrm{SS+GRPO}}$
\end{algorithmic}
\end{algorithm}

\section{Experiments}
\label{sec:experiments}
\label{sec:results}

\subsection{Experimental setup}
\label{sec:experimental_setup}

\paragraph{Datasets and metrics.}
We use MultiPathQA \citep{buckley2025giant}, comprising 934 slide-level questions across five tasks: GTEx tissue identification \citep{gtex2020atlas}, PANDA prostate grading \citep{bulten2022panda}, TCGA cancer diagnosis \citep{weinstein2013tcga}, TCGA-SlideBench-VQA \citep{chen2025slidechat}, and pathologist-authored TCGA-Expert-VQA introduced in MultiPathQA. We use 698 questions for training and the remaining 236 for evaluation, with no overlapping WSIs between the two splits. We report balanced accuracy for GTEx, PANDA, and TCGA classification, and accuracy for SlideBench-VQA and Expert-VQA. Our primary metric, macro-averaged accuracy (Macro), is the unweighted average of the five task-level scores, while micro-averaged accuracy (Micro) measures the proportion of correct answers across all 236 evaluation questions. Missing or invalid predictions are counted as incorrect.

\paragraph{Baselines.}
We consider four groups of baselines based on their evidence-access
and training settings. Fixed-input WSI models include SlideChat
\citep{chen2025slidechat} and MedGemma 1.5
\citep{sellergren2026medgemma15}. Training-free WSI agents include
GIANT \citep{buckley2025giant} with Gemini 3.5 Flash
\citep{google2026gemini35flash}, PathAgent
\citep{chen2025pathagent}, and BEACON \citep{wong2026beacon},
each evaluated using its native inference procedure.
For training-free MLLM agents, we compare coordinate-based
cropping (following GIANT) with semantic retrieval under matched backbones, including Qwen3-VL-8B
\citep{bai2025qwen3vl}, Lingshu-7B \citep{xu2025lingshu},
Qwen3.5-35B-A3B \citep{qwen2026qwen35}, and InternVL3-38B \citep{zhu2025internvl3}. We adopt CONCH \citep{lu2024conch} as the semantic retriever for its pathology-specific image--text representations and strong cross-modal retrieval capabilities. Candidate patches are extracted at level 0 with a size of $4096 \times 4096$ pixels and a stride of 4096.
Finally, matched student baselines use Qwen3.5-9B and
Qwen3.5-4B with frozen CONCH retrieval to compare untuned,
TT-SFT, SS-SFT, and their GRPO-refined policies.
The first two groups provide system-level comparisons,
while the latter two examine evidence access and
supervision under controlled settings.

\paragraph{Models and training.}
The controlled study uses Qwen3.5-9B and Qwen3.5-4B as students and Qwen3.5-35B-A3B as the teacher \citep{qwen2026qwen35}. TT and SS start from the same pool of 698 questions and use the same student backbones, retrieval interface, and optimization settings. Their supervision is constructed from teacher-generated and student-generated interaction histories, respectively. SFT applies rank-16 LoRA \citep{hu2022lora} (alpha 32, dropout 0.05) on the language model's attention and MLP projections, with learning rate $2\times10^{-4}$, effective batch
size 16. GRPO uses a separate
rank-16 LoRA adapter (dropout 0), four rollouts per question, and a learning rate of
$3\times10^{-6}$. Both stages run for one epoch, with the visual encoder and retriever kept frozen throughout. Additional implementation details are provided in Appendix~\ref{sec:supp-partA}.

\paragraph{Reporting protocol.}
We repeat TT and SS training with three random seeds (42, 43, and 44) to assess the effectiveness and consistency of student-state supervision. Table~\ref{tab:training} reports mean performance and standard deviations (SDs) across runs, while Figure~\ref{fig:evidence-seeking-behavior-a} shows mean retrieval persistence. For the overall performance comparison and detailed policy analyses, we use the final checkpoints from a common reference run (seed 42), which achieves the highest Macro accuracy for STAGER with Qwen3.5-9B. Unless otherwise specified, subsequent analyses use the same reference checkpoints. Full per-seed results and additional multi-seed behavioral analyses are provided in Appendices B and D, respectively.

\subsection{Overall performance}
\label{sec:overall-performance}

\begin{table}[tb]
\centering
\small
\setlength{\tabcolsep}{3pt}
\caption{Performance comparison across five WSI question answering tasks. Entries report original-sample scores with bootstrap SDs in parentheses (see Sec.~\ref{sec:supp-dataset}), with trained models evaluated using the reference checkpoints. Semantic retrieval uses a frozen CONCH retriever throughout and improves Macro over coordinate-based cropping across four training-free MLLM backbones. Under the same retrieval interface, STAGER further improves Qwen3.5-9B from 35.25 to 44.77 (+9.52 pp). Methods are grouped by evidence access and training settings. Macro is the primary evaluation metric, and bold indicates the best score in each column within each group.}
\label{tab:supp_table_sota_bootstrap}
\begin{adjustbox}{max width=\textwidth}
\begin{tabular}{@{\hspace{6pt}}llrrrrrrr@{\hspace{6pt}}}
\toprule
Method & Evidence access & GTEx & PANDA & TCGA & SB-VQA & Exp-VQA & Micro & \textbf{Macro} \\
\midrule
\rowcolor[gray]{0.93}
\multicolumn{9}{@{\hspace{6pt}}l}{\textit{Fixed-input WSI models}} \\
\addlinespace[2pt]
SlideChat (Qwen2.5-7B) & Slide-level embeddings & \meansd{5.00}{0.93} & \meansd{16.67}{0.18} & \meansd{4.55}{1.11} & \textbf{\meansd{68.00}{6.46}} & \textbf{\meansd{34.38}{8.47}} & \textbf{\meansd{27.54}{2.47}} & \textbf{\meansd{25.72}{2.10}} \\
MedGemma 1.5 (4B) & Multi-tile input & \textbf{\meansd{25.17}{5.25}} & \textbf{\meansd{19.98}{5.51}} & \textbf{\meansd{6.44}{3.31}} & \meansd{44.00}{6.90} & \meansd{21.88}{7.43} & \meansd{24.15}{2.68} & \meansd{23.49}{2.59} \\
\midrule
\rowcolor[gray]{0.93}
\multicolumn{9}{@{\hspace{6pt}}l}{\textit{Training-free WSI agents}} \\
\addlinespace[2pt]
GIANT (Gemini 3.5 Flash) & Coordinate-based cropping & \textbf{\meansd{82.33}{5.64}} & \textbf{\meansd{43.48}{6.87}} & \textbf{\meansd{45.83}{6.50}} & \meansd{40.00}{6.72} & \textbf{\meansd{59.38}{8.90}} & \textbf{\meansd{54.24}{3.12}} & \textbf{\meansd{54.20}{3.07}} \\
PathAgent & Agent-guided ROI selection & \meansd{54.67}{6.58} & \meansd{22.86}{5.54} & \meansd{6.59}{3.24} & \meansd{44.00}{6.87} & \meansd{37.50}{8.90} & \meansd{32.63}{2.96} & \meansd{33.12}{3.02} \\
BEACON & EIG-guided patch selection & \meansd{44.25}{6.79} & \meansd{17.95}{4.99} & \meansd{17.20}{3.79} & \textbf{\meansd{50.00}{6.81}} & \meansd{40.62}{9.05} & \meansd{33.47}{3.01} & \meansd{34.00}{3.01} \\
\midrule
\rowcolor[gray]{0.93}
\multicolumn{9}{@{\hspace{6pt}}l}{\textit{Training-free MLLM Agents}} \\
\addlinespace[2pt]
\multirow{2}{*}{Qwen3-VL-8B} & Coordinate-based cropping & \meansd{12.50}{4.39} & \meansd{16.45}{3.22} & \meansd{7.88}{3.55} & \meansd{34.00}{6.77} & \meansd{37.50}{8.49} & \meansd{19.49}{2.60} & \meansd{21.67}{2.61} \\
 & Semantic retrieval & \meansd{25.17}{5.81} & \meansd{8.33}{3.74} & \meansd{8.48}{3.85} & \meansd{52.00}{6.95} & \meansd{46.88}{8.91} & \meansd{25.85}{2.49} & \meansd{28.17}{2.73} \\
\cmidrule(lr){2-9}
\multirow{2}{*}{Lingshu-7B} & Coordinate-based cropping & \meansd{20.33}{5.32} & \meansd{15.28}{6.08} & \meansd{10.61}{3.81} & \meansd{34.00}{6.74} & \meansd{34.38}{8.58} & \meansd{23.31}{2.55} & \meansd{22.92}{2.70} \\
 & Semantic retrieval & \meansd{22.25}{5.95} & \meansd{23.50}{6.27} & \meansd{16.67}{5.08} & \meansd{42.00}{6.98} & \meansd{46.88}{9.09} & \meansd{29.66}{2.89} & \meansd{30.26}{3.09} \\
\cmidrule(lr){2-9}
\multirow{2}{*}{Qwen3.5-35B-A3B} & Coordinate-based cropping & \meansd{50.67}{6.57} & \meansd{20.62}{5.78} & \meansd{19.09}{5.23} & \meansd{52.00}{6.99} & \textbf{\meansd{56.25}{9.11}} & \meansd{38.98}{2.96} & \meansd{39.73}{2.91} \\
 & Semantic retrieval & \textbf{\meansd{54.67}{6.13}} & \textbf{\meansd{24.89}{5.69}} & \textbf{\meansd{35.15}{6.01}} & \textbf{\meansd{54.00}{6.90}} & \textbf{\meansd{56.25}{8.80}} & \textbf{\meansd{44.07}{3.12}} & \textbf{\meansd{44.99}{3.04}} \\
\cmidrule(lr){2-9}
\multirow{2}{*}{InternVL3-38B} & Coordinate-based cropping & \meansd{18.33}{4.36} & \meansd{2.78}{2.75} & \meansd{10.00}{2.90} & \meansd{26.00}{6.37} & \meansd{28.12}{8.09} & \meansd{15.68}{2.37} & \meansd{17.05}{2.36} \\
 & Semantic retrieval & \meansd{19.33}{5.02} & \meansd{9.72}{4.72} & \meansd{11.36}{3.30} & \meansd{42.00}{6.83} & \meansd{25.00}{7.69} & \meansd{19.49}{2.48} & \meansd{21.48}{2.60} \\
\midrule
\rowcolor[gray]{0.93}
\multicolumn{9}{@{\hspace{6pt}}l}{\textit{\method and matched baselines (Qwen3.5-9B)}} \\
\addlinespace[2pt]
\multirow{3}{*}{Qwen3.5-9B (untuned)} & Thumbnail only & \meansd{34.00}{6.54} & \meansd{16.67}{0.75} & \meansd{19.32}{5.40} & \meansd{36.00}{6.83} & \meansd{46.88}{9.16} & \meansd{28.39}{2.79} & \meansd{30.57}{2.77} \\
 & Coordinate-based cropping & \meansd{45.08}{6.96} & \meansd{13.78}{2.54} & \meansd{17.42}{5.14} & \meansd{38.00}{6.65} & \textbf{\meansd{65.62}{8.72}} & \meansd{33.47}{2.86} & \meansd{35.98}{2.81} \\
 & Semantic retrieval & \meansd{51.75}{6.93} & \meansd{13.68}{3.08} & \meansd{16.82}{4.93} & \meansd{44.00}{7.03} & \meansd{50.00}{8.98} & \meansd{34.32}{2.96} & \meansd{35.25}{2.85} \\
\cmidrule(lr){2-9}
\textbf{\method{} (SFT)} & Semantic retrieval & \meansd{58.00}{6.34} & \meansd{16.67}{3.33} & \meansd{28.48}{6.02} & \textbf{\meansd{50.00}{7.16}} & \meansd{56.25}{8.53} & \meansd{42.37}{3.15} & \meansd{41.88}{2.96} \\
\textbf{\method{} (SFT + GRPO)} & Semantic retrieval & \textbf{\meansd{63.83}{6.19}} & \textbf{\meansd{20.73}{4.59}} & \textbf{\meansd{33.03}{5.70}} & \textbf{\meansd{50.00}{7.11}} & \meansd{56.25}{8.53} & \textbf{\meansd{45.76}{3.16}} & \textbf{\meansd{44.77}{2.96}} \\
\bottomrule
\end{tabular}
\end{adjustbox}
\end{table}

Table~\ref{tab:supp_table_sota_bootstrap} compares \method with existing WSI models and training-free agents across five tasks. All three training-free WSI agents outperform the fixed-input baselines, suggesting the value of acquiring visual evidence interactively. GIANT, powered by the proprietary Gemini 3.5 Flash, achieves the highest overall Macro (54.20\%) using coordinate-based cropping. However, this strong performance does not readily extend to open-weight MLLMs ranging from 7B to 38B parameters, which achieve substantially lower Macro scores (17.05\%--39.73\%) with the same navigation approach.

Decoupling spatial retrieval from agent reasoning offers a practical alternative. Across four open-weight backbones, semantic retrieval with frozen CONCH improves Macro over coordinate-based cropping by 4.43--7.34 percentage points. These improvements suggest that semantic retrieval can reduce the burden of explicit spatial control, allowing the agent to focus on what evidence to seek and how to reason over it.

Building on this interface, \method further improves interactive reasoning through policy training. For Qwen3.5-9B, CONCH retrieval increases Macro from 30.57\% with thumbnail-only input to 35.25\% without training, comparable to coordinate-based cropping (35.98\%). With the retrieval interface fixed, \method further raises Macro to 41.88\% after SFT and 44.77\% after GRPO in its best-performing run, improving all five tasks over the untuned agent. Notably, the trained 9B model achieves performance comparable to the unadapted Qwen3.5-35B-A3B using the same interface (44.77\% vs. 44.99\% Macro), while attaining higher Micro (45.76\% vs. 44.07\%). These results highlight the potential of training smaller models for interactive WSI reasoning.

\subsection{Student-state supervision}
\label{sec:student-states-results}

\begin{table}[tbp]
\centering
\small
\setlength{\tabcolsep}{3pt}
\caption{Comparison of teacher-trajectory and student-state supervision across two student backbones. Trained models report mean performance (SD) across three independent training runs, while untuned baselines are single-run results. Bold marks the highest mean in each column within each backbone.}
\label{tab:training}
\begin{adjustbox}{max width=\textwidth}
\begin{tabular}{@{\hspace{6pt}}llrrrrrrr@{\hspace{6pt}}}
\toprule
Student & Training & GTEx & PANDA & TCGA & SB-VQA & Exp-VQA & Micro & \textbf{Macro} \\
\midrule
\rowcolor[gray]{0.93}
\multicolumn{9}{@{\hspace{6pt}}l}{\textit{Qwen3.5-9B with CONCH retrieval}} \\
9B & Untuned & 51.75 & 13.68 & 16.82 & 44.00 & 50.00 & 34.32 & 35.25 \\
 & TT-SFT & \meansd{58.36}{3.80} & \meansd{14.71}{4.82} & \meansd{24.17}{2.80} & \meansd{46.00}{2.00} & \meansd{51.04}{7.22} & \meansd{38.70}{1.07} & \meansd{38.86}{1.23} \\
 & \shortstack[l]{TT-SFT + GRPO} & \meansd{61.14}{2.64} & \meansd{16.56}{5.56} & \meansd{23.99}{0.83} & \meansd{40.00}{4.00} & \textbf{\meansd{56.25}{5.41}} & \meansd{38.70}{1.07} & \meansd{39.59}{0.99} \\
 & \textbf{\method{} (SFT)} & \meansd{59.25}{3.31} & \meansd{15.28}{3.67} & \textbf{\meansd{28.11}{1.07}} & \textbf{\meansd{48.00}{3.46}} & \meansd{55.21}{1.80} & \meansd{41.24}{0.98} & \meansd{41.17}{0.64} \\
 & \textbf{\method{} (SFT + GRPO)} & \textbf{\meansd{61.47}{2.29}} & \textbf{\meansd{17.98}{3.70}} & \meansd{28.01}{10.04} & \meansd{47.33}{6.43} & \meansd{52.08}{7.22} & \textbf{\meansd{42.23}{3.07}} & \textbf{\meansd{41.38}{3.10}} \\
\addlinespace[2pt]
\rowcolor[gray]{0.93}
\multicolumn{9}{@{\hspace{6pt}}l}{\textit{Qwen3.5-4B with CONCH retrieval}} \\
4B & Untuned & \textbf{56.58} & 15.06 & 26.29 & 40.00 & \textbf{59.38} & 37.71 & 39.46 \\
 & TT-SFT & \meansd{45.97}{4.03} & \meansd{18.34}{5.90} & \meansd{26.31}{5.41} & \textbf{\meansd{42.67}{8.08}} & \meansd{54.17}{4.77} & \meansd{36.44}{2.36} & \meansd{37.49}{2.23} \\
 & \shortstack[l]{TT-SFT + GRPO} & \meansd{47.58}{4.40} & \textbf{\meansd{23.40}{6.12}} & \meansd{27.12}{7.11} & \meansd{36.67}{6.11} & \meansd{51.04}{6.51} & \meansd{37.15}{1.91} & \meansd{37.16}{0.61} \\
 & \textbf{\method{} (SFT)} & \meansd{52.86}{7.05} & \meansd{20.30}{3.15} & \meansd{30.51}{2.43} & \meansd{38.00}{2.00} & \textbf{\meansd{59.38}{3.12}} & \meansd{39.97}{1.36} & \meansd{40.21}{1.96} \\
 & \textbf{\method{} (SFT + GRPO)} & \meansd{54.39}{4.61} & \meansd{22.54}{3.44} & \textbf{\meansd{33.71}{4.74}} & \meansd{41.33}{5.03} & \meansd{58.33}{4.77} & \textbf{\meansd{41.10}{1.12}} & \textbf{\meansd{42.06}{1.17}} \\
\bottomrule
\end{tabular}
\end{adjustbox}
\end{table}

To evaluate the effectiveness and consistency of \method, we compare student-state (SS) supervision with teacher-trajectory (TT) supervision across two student backbones and three independent training runs. As Table~\ref{tab:training} shows, SS-SFT consistently achieves higher average Macro than TT-SFT, reaching 41.17\% versus 38.86\% for 9B (+2.31 points) and 40.21\% versus 37.49\% for 4B (+2.72 points). Notably, for 4B, while TT-SFT reduces Macro below the untuned baseline (37.49\% vs. 39.46\%), SS-SFT improves it to 40.21\%. These results suggest that supervising student-visited states is more effective than imitating complete teacher trajectories.

The advantage of SS supervision carries over to outcome-based refinement. After applying the same GRPO procedure, SS-initialized policies continue to outperform their TT counterparts, reaching 41.38\% versus 39.59\% Macro for 9B and 42.06\% versus 37.16\% for 4B. Although GRPO yields mixed results, with modest average gains for 9B and a larger improvement for 4B under SS supervision, SS-initialized policies retain their advantage over TT-initialized counterparts after refinement. This suggests that the choice of supervision strategy matters beyond the initial SFT stage. Additional experiments on MiMo-VL-7B-RL and Lingshu-7B further confirm the advantage of SS supervision over TT across four student backbones, both before and after GRPO refinement (Appendix~\ref{sec:supp-seed-results}).

\begin{figure}[tbp]
    \centering
    \begin{subfigure}[b]{0.403\textwidth}
        \centering
        \includegraphics[width=\linewidth]{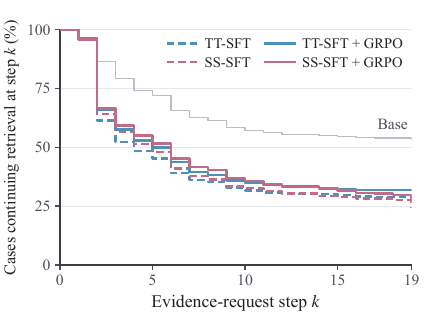}
        \caption{Evidence-request continuation}
        \label{fig:evidence-seeking-behavior-a}
    \end{subfigure}
    \hfill
    \begin{subfigure}[b]{0.528\textwidth}
        \centering
        \includegraphics[width=\linewidth]{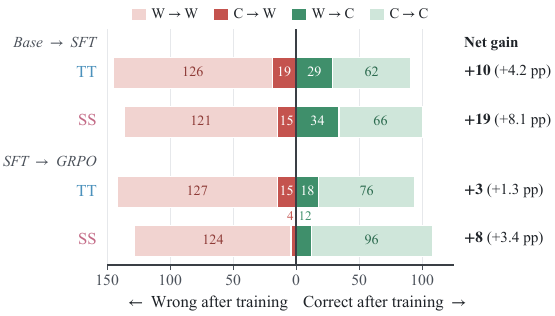}
        \caption{Prediction transitions across training stages}
        \label{fig:evidence-seeking-behavior-b}
    \end{subfigure}
    \caption{Evidence-seeking behavior of Qwen3.5-9B policies. (a) Mean retrieval persistence across three training runs. (b) Paired correctness transitions across training stages in the reference run, where W and C denote wrong and correct predictions, respectively.}
    \label{fig:evidence-seeking-behavior}
\end{figure}

\subsection{Interaction behavior}
\label{sec:interactive-behavior}

We then examine how different supervision strategies shape the agents' evidence-seeking behavior, both across the evaluation set and through an illustrative case.

\paragraph{Aggregate behavior.}
Figure~\ref{fig:evidence-seeking-behavior-a} shows how training changes retrieval persistence across three seeds. Both TT-SFT and SS-SFT substantially reduce the long tail of evidence requests compared with the untuned model. Subsequent GRPO slightly increases retrieval persistence for both policies, suggesting a greater tendency to gather additional evidence before answering.

Figure~\ref{fig:evidence-seeking-behavior-b} examines how training affects correctness. Compared with the untuned model, SS-SFT corrects more errors (34 vs. 29) while losing fewer previously correct predictions (15 vs. 19) than TT-SFT, yielding a larger net improvement (+19 vs. +10 cases). This distinction becomes more apparent after GRPO. Although TT-initialized refinement corrects more errors (18 vs. 12), it also loses considerably more correct predictions (15 vs. 4), resulting in a smaller net gain (+3 vs. +8 cases). These results suggest that SS supervision better balances error correction with preserving correct predictions throughout training. Detailed trajectory-level analyses across three seeds and both Qwen3.5 student backbones are provided in Appendix~\ref{sec:supp-partD}.

\begin{figure}[tbp]
    \centering
    \resizebox{\textwidth}{!}{%
        \includegraphics[
            trim={0cm 4cm 0cm 2.5cm},
            clip
        ]{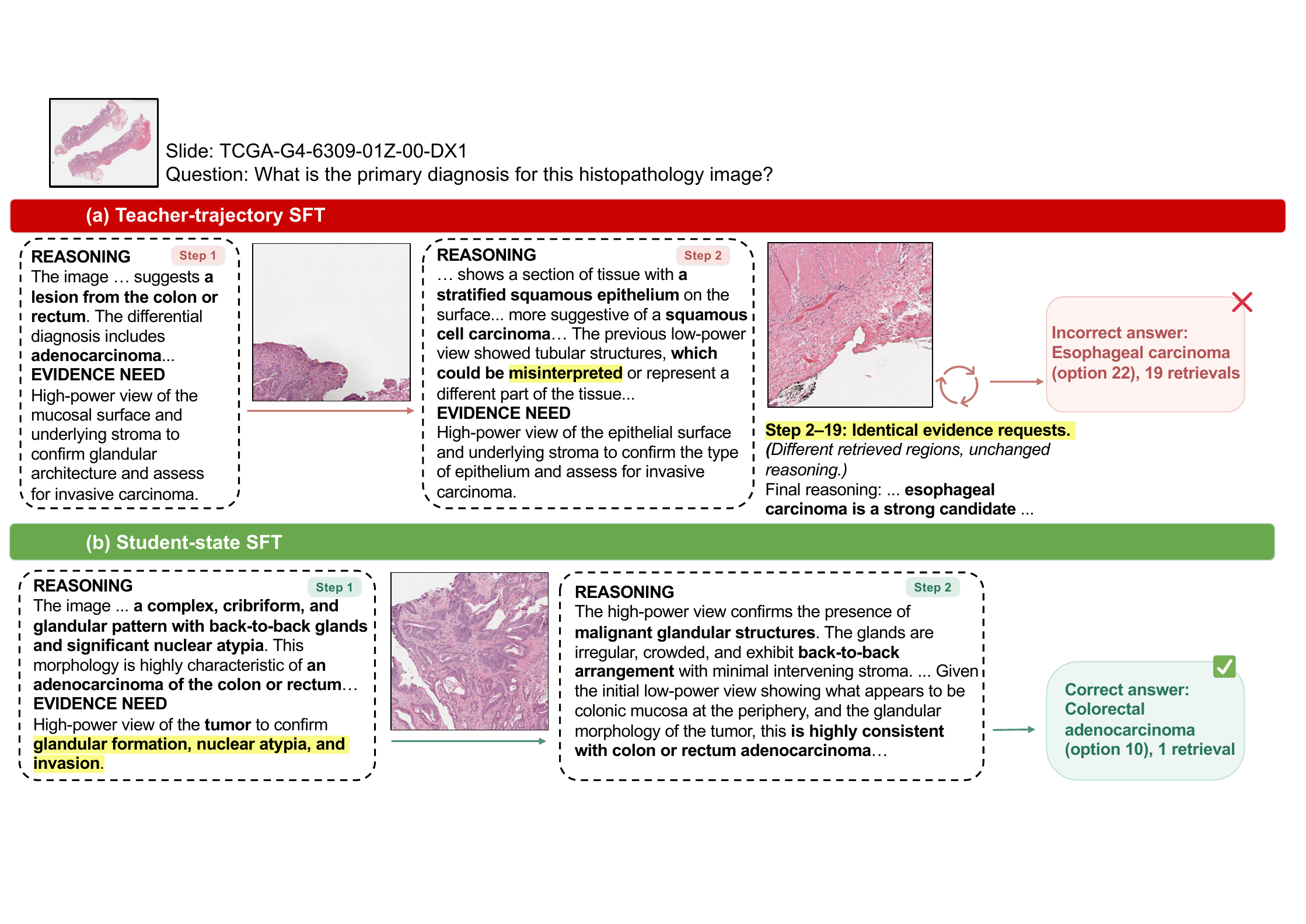}%
    }
    \caption{Contrasting evidence-seeking behaviors under different supervision strategies.
    Teacher-trajectory SFT exhibits diagnostic drift and repetitive evidence requests, whereas \method{} (SFT) retrieves targeted tumor evidence and reaches the correct diagnosis.}
    \label{fig:case-study}
\end{figure}

\paragraph{A trajectory-level contrast.}
Figure~\ref{fig:case-study} illustrates how two policies can follow different reasoning paths despite starting from the same visual evidence. In this case, both models initially identify features suggestive of a colorectal origin, but their subsequent interactions diverge. TT-SFT requests a closer view of the mucosal surface and underlying stroma, yet misinterprets the largely background-dominated patch as squamous epithelium. It then repeats the same evidence request for 18 more retrievals, eventually answering an incorrect diagnosis of esophageal carcinoma. In contrast, SS-SFT directly seeks evidence of tumor gland formation, nuclear atypia, and invasion. The retrieved patch reveals irregular glandular structures, allowing the model to confirm colorectal adenocarcinoma after a single retrieval. This case highlights how SS-SFT guides more effective evidence seeking and reasoning, while TT-SFT struggles to recover from an initial misinterpretation.

\subsection{Beyond evidence selection}
\label{sec:evidence-conditioned-results}

To disentangle the effects of evidence selection and policy training, we further evaluate the Qwen3.5-9B policies under a fixed-evidence setting. For each question, all policies receive patches in the same question-ranked order, regardless of their generated evidence requests. We allow agents to retrieve up to $K\in\{1,3,5\}$ patches, while allowing it to terminate dynamically and provide an early response.

\begin{table}[t]
\centering
\footnotesize
\setlength{\tabcolsep}{6pt}
\caption{Adaptive and fixed-evidence evaluation of Qwen3.5-9B policies. Under fixed evidence setting, all policies receive the same question-ranked patches regardless of their requests. Bold indicates the highest Micro and Macro scores for each setting.}
\label{tab:budget}
\begin{tabular}{lrrrrrr}
\toprule
& \multicolumn{2}{c}{\shortstack{Untuned\\9B}} & \multicolumn{2}{c}{\shortstack{\method{}\\(SFT)}} &
\multicolumn{2}{c}{\shortstack{\method{}\\(SFT+GRPO)}} \\
\cmidrule(lr){2-3}\cmidrule(lr){4-5}\cmidrule(lr){6-7}
Evidence & Micro & \textbf{Macro} & Micro & \textbf{Macro} & Micro & \textbf{Macro} \\
\midrule
Adaptive & 34.32 & 35.25 & 42.37 & 41.88 & \textbf{45.76} & \textbf{44.77} \\
$K=1$ & 35.17 & 37.32 & \textbf{44.07} & \textbf{43.35} & 41.95 & 41.78 \\
$K=3$ & 36.44 & 38.15 & 44.49 & 43.83 & \textbf{46.61} & \textbf{46.19} \\
$K=5$ & 40.25 & 41.10 & 44.92 & 43.92 & \textbf{46.61} & \textbf{46.36} \\
\bottomrule
\end{tabular}
\end{table}

As shown in Table~\ref{tab:budget}, training gains persist even when evidence selection is fixed. With one available patch ($K=1$), SS-SFT achieves 43.35\% Macro, compared with 37.32\% for the untuned model. This advantage holds at $K=3$ and $K=5$, where SS-SFT + GRPO achieves the highest Macro scores of 46.19\% and 46.36\%, respectively. Since the retrieved patches no longer depend on the agents' requests, these gains cannot be attributed solely to evidence selection. This suggests that effective interactive reasoning depends not only on finding relevant evidence, but also on learning how to use it. Notably, fixed evidence can outperform adaptive retrieval, suggesting joint retriever–policy optimization as a promising direction for future work.

\subsection{Generalization}
\label{sec:generalization}

To examine whether STAGER's gains extend beyond the training environment, we evaluate transfer across retrieval tools and pathology cohorts without additional training.

\paragraph{Transfer across retrieval tools.}

We replace CONCH with PLIP at inference using the Qwen3.5-9B policies. SS-SFT achieves 42.77\% Macro, outperforming the untuned PLIP baseline (35.20\%) and slightly exceeding its original CONCH performance (41.88\%). SS-SFT + GRPO also remains above the untuned baseline (41.76\%), but no longer outperforms SS-SFT, unlike its performance with CONCH. This contrast suggests that while the gains from SS supervision transfer across retrievers, the additional benefits of GRPO may depend more strongly on the retrieval environment used during training.

\paragraph{Transfer to an external cohort.}
We further evaluate the same policies on 240 questions from SlideBench-VQA-CPTAC \citep{chen2026slidechat}. SS-SFT improves accuracy from 32.08\% for the untuned model to 37.50\%, while SS-SFT + GRPO reaches 37.08\%. Both trained policies outperform the untuned baseline without adaptation to the new cohort, although GRPO offers no further improvement over SFT. Together, these results demonstrate that STAGER's improvements over the untuned policy extend beyond the original retrieval tool and evaluation cohort.

\section{Conclusion}
\label{sec:discussion}

In this work, we introduce STAGER, a student-state-aligned training framework for interactive gigapixel image reasoning. By combining a frozen retrieval interface with teacher guidance at student-visited states, STAGER outperforms conventional teacher-trajectory imitation across two student backbones. Our analyses further show that SS-trained agents better preserve correct predictions while correcting errors, their advantage persists even when evidence selection is fixed, suggesting that STAGER improves how agents reason over and make decisions from visual evidence. These findings suggest that effective WSI reasoning depends not only on finding relevant visual evidence, but also on learning how to use it throughout an interaction. Beyond pathology, this training principle may benefit other tool-using multimodal agents whose actions determine their subsequent observations.

\section*{Acknowledgments}
This project has received funding from the European Union's Horizon Europe research and innovation programme under the Marie Sk{\l}odowska-Curie grant agreement No 101177564 --- HAIF.

Shaoxiong Ji gratefully acknowledges the support of Foundation PS through the PS Fellowship.

The authors wish to acknowledge CSC -- IT Center for Science, Finland, for computational resources.

Co-funded by the European Union. Views and opinions expressed are however those of the author(s) only and do not necessarily reflect those of the European Union or the European Research Executive Agency (REA). Neither the European Union nor the granting authority can be held responsible for them.

\medskip
\noindent\raisebox{-0.5\height}{\includegraphics[height=1.1cm]{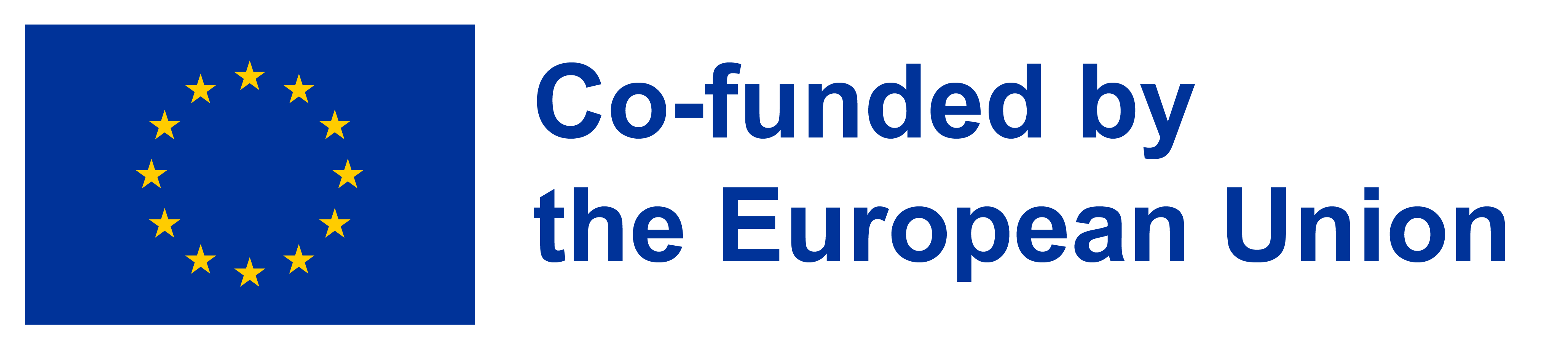}}\hspace{1.5em}%
\raisebox{-0.5\height}{\includegraphics[height=1.1cm]{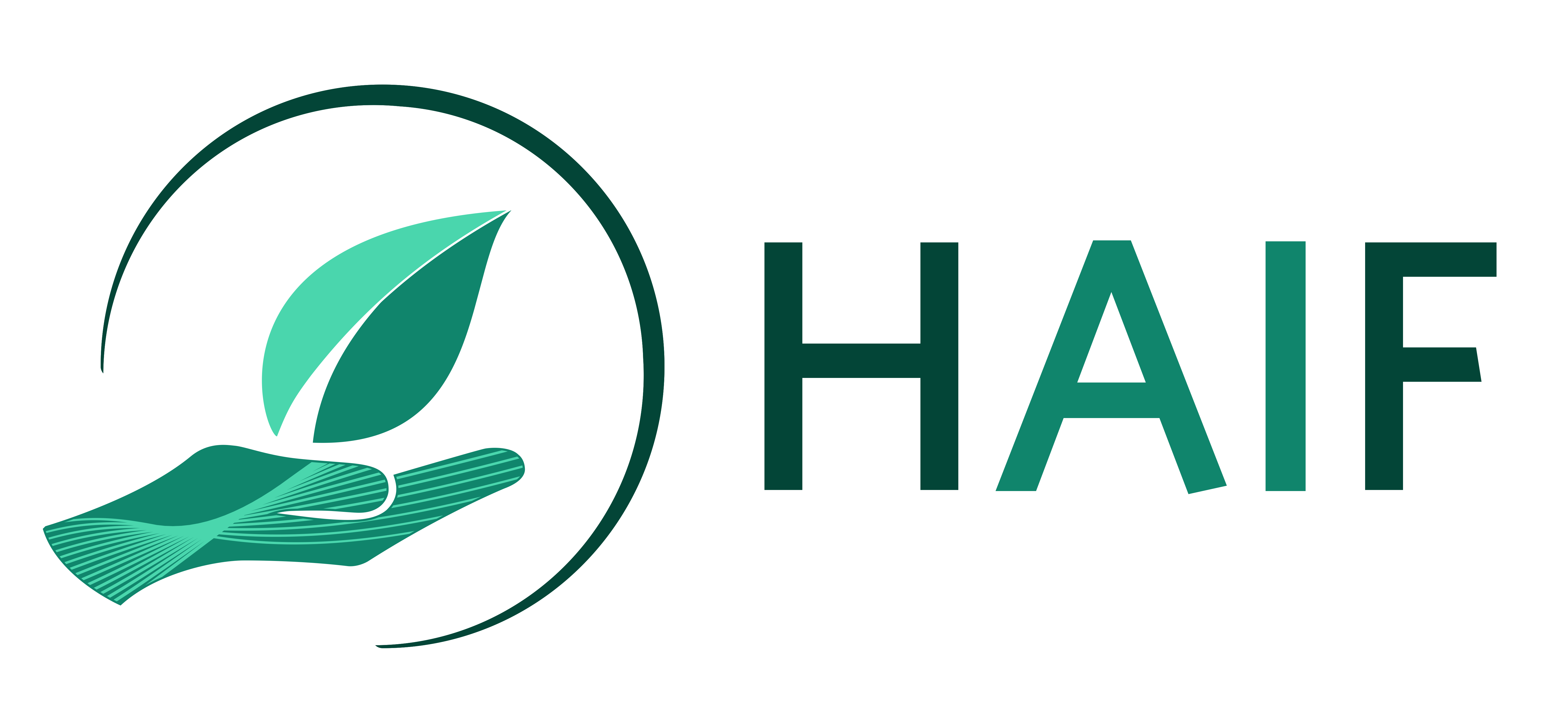}}

\section*{LLM Usage Statement}
OpenAI ChatGPT was used to assist with research ideation, experimental planning, manuscript organization, drafting, editing, and discussion of experimental results. OpenAI Codex was used to assist with code development, review, and debugging for training, evaluation, and visualization. All experimental results were verified by the authors, who remain fully responsible for the research methodology, scientific claims, interpretations, and final manuscript.

\bibliography{references}

\newpage
\appendix

\counterwithin{figure}{section}
\counterwithin{table}{section}
\counterwithin{equation}{section}

\section{Evaluation Setup and Implementation Details}
\label{sec:supp-partA}

\subsection{Dataset composition and evaluation protocol}
\label{sec:supp-dataset}

We use MultiPathQA \citep{buckley2025giant} for training and evaluation in our main experiments. The dataset combines GTEx \citep{gtex2020atlas}, PANDA \citep{bulten2022panda}, TCGA \citep{weinstein2013tcga}, and SlideBench-VQA \citep{chen2025slidechat} tasks with its pathologist-authored Expert-VQA questions.

\begin{table}[h]
\centering
\caption{MultiPathQA question counts by task in our training and evaluation splits.}
\label{tab:supp_table_splitsizes}
\begin{tabular}{lrr}
\toprule
Subset & Train & Evaluation \\
\midrule
GTEx & 143 & 48 \\
PANDA & 148 & 49 \\
TCGA & 164 & 57 \\
TCGA-Expert-VQA & 96 & 32 \\
TCGA-SlideBench-VQA & 147 & 50 \\
\midrule
Total & 698 & 236 \\
\bottomrule
\end{tabular}
\end{table}

Table~\ref{tab:supp_table_splitsizes} summarizes the composition of MultiPathQA, comprising 698 training questions and 236 evaluation questions across five tasks. All methods are evaluated on the same 236-question set. Data splits are constructed at the WSI level, with patient or donor overlap with the training pool identified in 14 evaluation questions across TCGA and GTEx. Patient-level overlap for PANDA could not be determined given the available metadata. In our evaluation, four GTEx whole-slide image files are unavailable, and one additional GTEx case lacks the required patch or retrieval artifacts. These five cases are retained in the evaluation denominator and scored as incorrect for all methods. Accordingly, performance metrics and paired trajectory analyses are computed over all 236 questions, while descriptive rollout statistics in Table~\ref{tab:table_trajectory_behavior} are computed over the 231 cases with non-empty interaction trajectories.

We estimate evaluation uncertainty using 1,000 bootstrap replicates (seed 42), resampling slide–question pairs with replacement within each task. For each replicate, we recompute task-specific metrics and the aggregate Macro and Micro scores. Balanced accuracy is computed as the mean recall over classes present in each resample. We report original-sample scores with bootstrap standard deviations (SDs) in parentheses.

\subsection{Baseline implementations}
\label{sec:supp-baselines}

\paragraph{Fixed-input WSI models.}
We reproduce SlideChat using its released checkpoint and official inference
pipeline \citep{chen2025slidechat}. Tissue-filtered, non-overlapping
$224\!\times\!224$ patches at $20\times$ magnification are encoded by CONCH \citep{lu2024conch};
the resulting patch features are aggregated by the released two-layer LongNet \citep{ding2023longnet}
encoder and projector and passed to Qwen2.5-7B-Instruct \citep{qwen2024qwen25} for greedy decoding.
MedGemma 1.5 uses the official whole-slide multi-patch pattern
\citep{sellergren2026medgemma15}. We extract non-overlapping
$896\!\times\!896$ tissue tiles at $10\times$ magnification, select at most
125 tiles per slide by deterministic sampling (seed 128), and provide them in
a single prompt to MedGemma 1.5 4B with greedy decoding.

\paragraph{Training-free WSI agents.}
We reproduce three existing agents with their native inference procedures.
GIANT \citep{buckley2025giant} uses Gemini 3.5 Flash
\citep{google2026gemini35flash} to navigate directly in slide coordinates: beginning with a whole-slide thumbnail, the model
iteratively predicts Level-0 bounding boxes, inspects the corresponding
high-resolution crops, and reasons over the accumulated interaction history.

PathAgent \citep{chen2025pathagent} uses CLAM \citep{lu2021clam} to segment tissue and generate a pool of
$4096\!\times\!4096$ Level-0 patches. Quilt-LLaVA \citep{seyfioglu2024quiltllava}
first produces offline descriptions for this pool, and PLIP \citep{huang2023plip} features support
semantic retrieval. An initial question-conditioned PLIP search retrieves the top 10\% of candidate patches. In each round, Patho-R1-7B \citep{zhang2025pathor1} adds question-specific
descriptions for up to five selected patches, and a Qwen3-4B \citep{yang2025qwen3} executor decides
whether to answer, inspect a region at higher magnification, or continue
searching. When further evidence is requested, PLIP retrieves the top 5\% of
remaining patches using the executor's missing-information query. We retain
the released limit of five rounds.

BEACON \citep{wong2026beacon} shares the CLAM-derived patch pool and offline Quilt-LLaVA descriptions with our PathAgent reproduction, but adopts its own PLIP feature extraction and Bayesian evidence-acquisition strategy. At each round, PLIP retrieves the top 25 unvisited candidates, and Qwen3-Reranker-4B \citep{zhang2025qwen3embedding} scores each candidate–diagnostic-hypothesis pair. BEACON then selects five patches based on expected information gain. As in PathAgent, Patho-R1-7B generates question-conditioned descriptions, while a Qwen3-4B controller decides whether to answer, zoom, or continue retrieval. We retain the maximum of five acquisition rounds.

\paragraph{Training-free MLLM comparisons.}
We additionally evaluate Qwen3-VL-8B \citep{bai2025qwen3vl}, Lingshu-7B \citep{xu2025lingshu}, Qwen3.5-35B-A3B \citep{qwen2026qwen35},
InternVL3-38B \citep{zhu2025internvl3}, Qwen3.5-9B, Qwen3.5-4B, and MiMo-VL-7B-RL \citep{xiaomi2025mimovl} without agent-specific training.
The main-paper comparison uses coordinate-based cropping or semantic retrieval with frozen CONCH under matched reasoning-only interaction settings. The Qwen3.5-9B thumbnail-only
baseline instead receives a single $1024\!\times\!1024$ whole-slide overview
without navigation. Additional evidence-acquisition variants are examined in Sec.~\ref{sec:supp-interfaces}.

The shared system prompt for adaptive semantic retrieval is adapted from GIANT \citep{buckley2025giant} and provided below.

\begin{tcolorbox}[title=System Prompt, breakable, fonttitle=\bfseries\small, colback=black!3,
colframe=black!60, colbacktitle=black!75, coltitle=white,
boxrule=0.4pt, arc=1pt, left=5pt, right=5pt, top=3pt, bottom=3pt]
\small\raggedright\setlength{\parindent}{0pt}\setlength{\parskip}{2pt}
You are GIANT (Gigapixel Image Agent for Navigating Tissue), an expert computational pathologist.\par
\smallskip
TASK:\par
Answer the user's question about a Whole Slide Image (WSI) by iteratively examining evidence.\par
\smallskip
IMAGE CONTEXT:\par
- The current view is either a low-resolution thumbnail or zoomed-in patches.\par
\smallskip
REASONING PROCESS (HIERARCHICAL ANALYSIS):\par
1. Observation: state morphology actually supported by the current and previously viewed images.\par
2. Current hypothesis + uncertainty: state the leading possibilities and exactly what missing evidence prevents a firm conclusion. If consecutive patches are uninformative, change from confirming the same structure to evidence that discriminates between hypotheses, or explicitly acknowledge that the region is unhelpful.\par
3. Next discriminative evidence: name specific morphology that would reduce the uncertainty.\par
\smallskip
ACTIONS:\par
- retrieve: use when more evidence is needed. Set evidence\_need to one concise, morphology-focused retrieval request. The system will use CONCH to select the highest-relevance unvisited patch. Set answer\_text to null.\par
- answer: use when evidence is sufficient or on the final step. Set evidence\_need to null and answer\_text to the final answer.\par
\smallskip
CONSTRAINTS:\par
- You decide only whether to retrieve another patch or answer.\par
- Use the limited retrieval budget strategically.\par
- On the FINAL step, you MUST answer.
\end{tcolorbox}

\subsection{Fixed-evidence evaluation protocol}
\label{sec:supp-retrieval-protocol}

For the fixed-evidence evaluation in Table~\ref{tab:budget}, we construct a reference patch ranking using only the option-free question stem, excluding answer choices and model-generated evidence requests. The ranking is computed once using frozen CONCH cosine similarity over the same tissue-filtered patch pool as adaptive retrieval and is shared across all evaluated policies. Consequently, subsequent evidence requests do not affect the returned patch sequence.

Each policy may retrieve up to $K\in\{1,3,5\}$ patches from this fixed sequence or answer earlier. If fewer than $K$ patches are available, the last available patch is repeated for subsequent retrieval requests.

\subsection{Supervision data construction}
\label{sec:supp-data-construction}

Both teacher-trajectory (TT) and student-state (SS) supervision are constructed from the same pool of training questions using a frozen Qwen3.5-35B-A3B teacher. We collect trajectories with deterministic decoding (temperature 0). For TT, the teacher generates complete interaction trajectories, and its responses at visited states serve directly as supervision targets. For SS, the corresponding unadapted student generates interaction trajectories, and the teacher provides a response at each student-visited pre-action state. These teacher responses are used only as supervision labels and are never executed, preserving the original student-generated interaction histories.
We retain valid trajectories regardless of final-answer correctness, excluding records with runtime errors and malformed teacher responses.
When annotating SS states, the teacher is conditioned on both the accumulated student interaction history and a teacher-only prompt instructing it to reassess the retrieved visual evidence without assuming the student's prior interpretations are correct. This additional prompt serves as teacher-side conditioning context, analogous to on-policy context distillation~\citep{ye2026opcd}:
\begin{quote}\small
Prior assistant reasoning may contain incorrect observations or unsupported
hypotheses. Treat retrieved images as primary evidence. Reassess the available
visual evidence independently, and do not assume previous diagnostic
interpretations are correct.
\end{quote}
For each supervision method, we group retained state–response pairs by slide–question pair and hold out approximately 10\% of the retained cases for SFT validation using seed 42. The resulting supervision datasets are constructed once and shared across all three training seeds (42, 43, and 44). Both TT and SS use the same full-completion SFT objective and optimization configuration for one epoch.

\subsection{SFT and GRPO implementation details}
\label{sec:supp-training-details}

Unless otherwise specified, we evaluate the final checkpoints from the reference run (seed 42), as defined in Sec.~\ref{sec:experimental_setup}. For the multi-seed study, we repeat both SFT and GRPO with seeds 42, 43, and 44, pairing each GRPO run with the SFT checkpoint from the same seed and keeping all other hyperparameters fixed.

\paragraph{SFT configuration.}
TT and SS use the same full-completion setup on one GPU with a single training
process: one epoch, per-device batch size 1 with 16 gradient-accumulation steps
(global effective batch size 16), learning rate
$2\times10^{-4}$, cosine scheduling with a 0.03 warmup ratio, bf16, no
quantization. The maximum sequence length is 32,768 tokens; image
inputs are capped at 10 per sample and resized within 50,176--802,816 pixels.
Samples exceeding ten-image limit are not discarded: preprocessing retains the
initial thumbnail, the current (most recent) patch, and the eight most recent
earlier patches. Older image payloads are removed while the complete textual
interaction history is retained.
We apply rank 16 LoRA \citep{hu2022lora}, $\alpha=32$, and dropout 0.05 to the language-model projections \texttt{q\_proj},
\texttt{k\_proj}, \texttt{v\_proj}, \texttt{o\_proj},
\texttt{gate\_proj}, \texttt{up\_proj}, and \texttt{down\_proj}; the
visual encoder and retriever remain frozen.

\paragraph{GRPO configuration and objective.}
For generated token $z_{j,k}$ with multimodal prefix $c_{j,k}$, the
importance ratio in the clipped actor objective is
\begin{equation}
 \rho_{j,k}(\theta)=
 \frac{\pi_\theta(z_{j,k}\mid c_{j,k})}
 {\pi_{\rm old}(z_{j,k}\mid c_{j,k})}.
\end{equation}
The reference is the frozen merged SFT initialization. RL trains a separate
zero-delta LoRA adapter with rank 16, $\alpha=32$, and zero dropout on
\texttt{q\_proj}, \texttt{k\_proj}, \texttt{v\_proj},
\texttt{o\_proj}, \texttt{gate\_proj}, \texttt{up\_proj}, and
\texttt{down\_proj}. Training uses one epoch, four sampled trajectories per
case, temperature 1.0, top-$p$ 1.0 with top-$k$ filtering disabled, and
learning rate $3\times10^{-6}$.
The implemented low-variance KL estimator is
\begin{equation}
\begin{aligned}
 \delta_{j,k}&=\log\pi_{\rm ref}(z_{j,k}\mid c_{j,k})
 -\log\pi_\theta(z_{j,k}\mid c_{j,k}),\\
 d_{j,k}^{\rm KL}&=e^{\delta_{j,k}}-\delta_{j,k}-1.
\end{aligned}
\end{equation}
Old-policy token log-probabilities are reused from the vLLM rollouts. The
actor loss is token-mean, with clipping at 0.2 and KL coefficient 0.005.
Reward is binary final-answer correctness. All-correct and all-wrong groups
receive zero advantage without refill. Execution or parsing errors are retried within the same trajectory, with three consecutive failures terminating the trajectory attempt. Forced answering allows up to three attempts. Separately, a trajectory that fails to satisfy the completion requirements or exceeds the response or context envelope is restarted from its original prompt, with at most three sampling attempts in total. Exhausting all three attempts raises an error before the actor update rather than training on an invalid trajectory; this safeguard was not triggered in the reported runs.

\paragraph{Computational resources.}
Across all four student backbones (4B--9B), SFT ran on a single NVIDIA GH200 GPU. GRPO training used two GH200 GPUs for the 4B model and four for the 7B and 9B models. Under the VeRL \citep{sheng2024hybridflow} hybrid engine, FSDP2 actor and reference-model computation shared the same GPU pool with asynchronous vLLM \citep{kwon2023vllm} rollouts, using rollout tensor parallelism of one.

\section{Training Variability Across Seeds and Backbones}
\label{sec:supp-seed-results}

\begin{table}[tb]
\centering
\small
\setlength{\tabcolsep}{3pt}
\caption{Per-seed and three-seed-mean Macro and Micro (\%) on the same 236
evaluation questions, across four student backbones. Trained rows report
original-sample scores for each training seed and their mean (sample SD)
across seeds 42, 43, and 44. Untuned rows are single-run point estimates
without a seed SD. Bold marks the highest value in each column
within a backbone.}
\label{tab:supp_table_training_seeds}
\begin{adjustbox}{max width=\textwidth}
\begin{tabular}{@{}lrrrrrrrr@{}}
\toprule
& \multicolumn{4}{c}{Macro (\%)} & \multicolumn{4}{c}{Micro (\%)} \\
\cmidrule(lr){2-5}\cmidrule(lr){6-9}
Training & Seed 42 & Seed 43 & Seed 44 & Mean (SD) &
Seed 42 & Seed 43 & Seed 44 & Mean (SD) \\
\midrule
\rowcolor[gray]{0.93}
\multicolumn{9}{@{}l}{\textit{Qwen3.5-9B with CONCH retrieval}} \\
Untuned & -- & -- & -- & 35.25 & -- & -- & -- & 34.32 \\
TT-SFT & 38.67 & 40.17 & 37.73 & \meansd{38.86}{1.23} & 38.56 & 39.83 & 37.71 & \meansd{38.70}{1.07} \\
TT-SFT + GRPO & 40.73 & 38.90 & 39.13 & \meansd{39.59}{0.99} & 39.83 & 38.56 & 37.71 & \meansd{38.70}{1.07} \\
\textbf{\method{} (SFT)} & 41.88 & \textbf{40.66} & \textbf{40.96} & \meansd{41.17}{0.64} & 42.37 & \textbf{40.68} & \textbf{40.68} & \meansd{41.24}{0.98} \\
\textbf{\method{} (SFT + GRPO)} & \textbf{44.77} & 38.68 & 40.68 & \textbf{\meansd{41.38}{3.10}} & \textbf{45.76} & 40.25 & \textbf{40.68} & \textbf{\meansd{42.23}{3.07}} \\
\addlinespace[2pt]
\rowcolor[gray]{0.93}
\multicolumn{9}{@{}l}{\textit{Qwen3.5-4B with CONCH retrieval}} \\
Untuned & -- & -- & -- & 39.46 & -- & -- & -- & 37.71 \\
TT-SFT & 38.00 & 35.06 & 39.42 & \meansd{37.49}{2.23} & 36.86 & 33.90 & 38.56 & \meansd{36.44}{2.36} \\
TT-SFT + GRPO & 36.82 & 37.87 & 36.80 & \meansd{37.16}{0.61} & 35.17 & 38.98 & 37.29 & \meansd{37.15}{1.91} \\
\textbf{\method{} (SFT)} & 38.92 & 42.47 & 39.24 & \meansd{40.21}{1.96} & 39.41 & \textbf{41.53} & 38.98 & \meansd{39.97}{1.36} \\
\textbf{\method{} (SFT + GRPO)} & \textbf{42.75} & \textbf{42.72} & \textbf{40.71} & \textbf{\meansd{42.06}{1.17}} & \textbf{42.37} & 40.68 & \textbf{40.25} & \textbf{\meansd{41.10}{1.12}} \\
\addlinespace[2pt]
\rowcolor[gray]{0.93}
\multicolumn{9}{@{}l}{\textit{MiMo-VL-7B-RL with CONCH retrieval}} \\
Untuned & -- & -- & -- & \textbf{28.18} & -- & -- & -- & 27.54 \\
TT-SFT & 24.06 & \textbf{28.70} & 22.36 & \meansd{25.04}{3.28} & 24.58 & 27.97 & 22.03 & \meansd{24.86}{2.98} \\
TT-SFT + GRPO & 21.49 & 24.57 & 25.97 & \meansd{24.01}{2.30} & 22.46 & 23.31 & 26.27 & \meansd{24.01}{2.00} \\
\textbf{\method{} (SFT)} & 27.76 & 24.89 & \textbf{27.98} & \meansd{26.88}{1.72} & 28.81 & 26.27 & \textbf{28.81} & \meansd{27.97}{1.47} \\
\textbf{\method{} (SFT + GRPO)} & \textbf{30.37} & 27.92 & 24.95 & \meansd{27.75}{2.71} & \textbf{31.36} & \textbf{28.81} & 27.97 & \textbf{\meansd{29.38}{1.76}} \\
\addlinespace[2pt]
\rowcolor[gray]{0.93}
\multicolumn{9}{@{}l}{\textit{Lingshu-7B with CONCH retrieval}} \\
Untuned & -- & -- & -- & 30.26 & -- & -- & -- & 29.66 \\
TT-SFT & 30.61 & \textbf{32.83} & 26.60 & \meansd{30.01}{3.16} & 29.66 & \textbf{31.36} & 26.69 & \meansd{29.24}{2.36} \\
TT-SFT + GRPO & 28.41 & 29.05 & 22.80 & \meansd{26.75}{3.44} & 27.97 & 28.81 & 24.58 & \meansd{27.12}{2.24} \\
\textbf{\method{} (SFT)} & \textbf{31.33} & 29.22 & 31.54 & \textbf{\meansd{30.69}{1.28}} & \textbf{31.78} & 30.08 & 29.66 & \textbf{\meansd{30.51}{1.12}} \\
\textbf{\method{} (SFT + GRPO)} & 28.16 & 27.57 & \textbf{32.85} & \meansd{29.53}{2.89} & 28.81 & 27.54 & \textbf{30.93} & \meansd{29.10}{1.71} \\
\bottomrule
\end{tabular}
\end{adjustbox}
\end{table}

Table~\ref{tab:supp_table_training_seeds} presents three-seed results across four student backbones.

For Qwen3.5 models, SS-SFT outperforms TT-SFT in all three 9B seeds and two of three 4B seeds. GRPO further improves the SS 4B policy in every seed, but improves the SS 9B policy only in seed 42, yielding similar three-seed mean Macro scores before and after GRPO (41.17\% vs. 41.38\%).

We extend the comparison to MiMo-VL-7B-RL and Lingshu-7B. SS-SFT achieves higher three-seed mean Macro than
TT-SFT for both backbones (26.88\% vs. 25.04\% for MiMo and 30.69\% vs.
30.01\% for Lingshu). After GRPO, SS-initialized policies likewise outperform
their TT-initialized counterparts (27.75\% vs. 24.01\% and 29.53\% vs.
26.75\%, respectively). The effect of GRPO is backbone-dependent: for MiMo, it improves both mean Macro (26.88\% to 27.75\%) and Micro (27.97\% to 29.38\%) after SS-SFT, although Macro remains below the untuned baseline (28.18\%). For Lingshu, SS-SFT achieves the highest mean Macro, while GRPO reduces both Macro and Micro.

Across all four backbones, SS consistently achieves higher three-seed mean Macro than TT after both SFT and GRPO. However, improvements over the untuned models and additional gains from GRPO vary across backbones, consistent with prior observations of model-dependent responses to RLVR~\citep{shao2025spurious}.

\section{Additional Comparisons and Generalization}
\label{sec:supp-partC}

\subsection{Additional evidence-acquisition interfaces}
\label{sec:supp-interfaces}

\begin{table}[tbp]
\centering
\small
\setlength{\tabcolsep}{3pt}
\caption{Evidence-acquisition interfaces for unadapted MLLM backbones.
Entries are original-sample scores with bootstrap SD in parentheses (see Sec.~\ref{sec:supp-dataset}). Bold marks
the highest score in each column within each backbone, including ties.}
\label{tab:supp_table_mllm_interfaces}
\begin{adjustbox}{max width=\textwidth}
\begin{tabular}{@{\hspace{6pt}}llrrrrrrr@{\hspace{6pt}}}
\toprule
Backbone & Evidence access & GTEx & PANDA & TCGA & SB-VQA & Exp-VQA & Micro & \textbf{Macro} \\
\midrule
\multirow{4}{*}{Qwen3-VL-8B} & Coordinate-based cropping (original) & \meansd{12.50}{4.39} & \meansd{16.45}{3.22} & \meansd{7.88}{3.55} & \meansd{34.00}{6.77} & \meansd{37.50}{8.49} & \meansd{19.49}{2.60} & \meansd{21.67}{2.61} \\
 & Coordinate-based cropping (ratio/flex) & \meansd{21.67}{5.17} & \textbf{\meansd{17.74}{3.33}} & \meansd{6.74}{3.22} & \meansd{36.00}{6.90} & \meansd{37.50}{8.58} & \meansd{22.03}{2.68} & \meansd{23.93}{2.68} \\
 & Semantic retrieval (PLIP) & \meansd{19.92}{5.07} & \meansd{8.33}{3.74} & \meansd{6.06}{2.46} & \meansd{42.00}{6.82} & \meansd{40.62}{8.46} & \meansd{21.19}{2.54} & \meansd{23.39}{2.68} \\
 & Semantic retrieval (CONCH) & \textbf{\meansd{25.17}{5.81}} & \meansd{8.33}{3.74} & \textbf{\meansd{8.48}{3.85}} & \textbf{\meansd{52.00}{6.95}} & \textbf{\meansd{46.88}{8.91}} & \textbf{\meansd{25.85}{2.49}} & \textbf{\meansd{28.17}{2.73}} \\
\cmidrule(lr){2-9}
\multirow{4}{*}{Lingshu-7B} & Coordinate-based cropping (original) & \meansd{20.33}{5.32} & \meansd{15.28}{6.08} & \meansd{10.61}{3.81} & \meansd{34.00}{6.74} & \meansd{34.38}{8.58} & \meansd{23.31}{2.55} & \meansd{22.92}{2.70} \\
 & Coordinate-based cropping (ratio/flex) & \textbf{\meansd{23.83}{5.50}} & \meansd{16.67}{6.24} & \meansd{12.27}{2.74} & \textbf{\meansd{44.00}{7.08}} & \meansd{28.12}{8.02} & \meansd{26.27}{2.78} & \meansd{24.98}{2.72} \\
 & Semantic retrieval (PLIP) & \meansd{18.08}{5.48} & \meansd{22.22}{5.70} & \meansd{9.09}{3.74} & \meansd{36.00}{6.75} & \meansd{37.50}{8.77} & \meansd{24.15}{2.62} & \meansd{24.58}{2.79} \\
 & Semantic retrieval (CONCH) & \meansd{22.25}{5.95} & \textbf{\meansd{23.50}{6.27}} & \textbf{\meansd{16.67}{5.08}} & \meansd{42.00}{6.98} & \textbf{\meansd{46.88}{9.09}} & \textbf{\meansd{29.66}{2.89}} & \textbf{\meansd{30.26}{3.09}} \\
\cmidrule(lr){2-9}
\multirow{4}{*}{Qwen3.5-35B-A3B} & Coordinate-based cropping (original) & \meansd{50.67}{6.57} & \meansd{20.62}{5.78} & \meansd{19.09}{5.23} & \meansd{52.00}{6.99} & \textbf{\meansd{56.25}{9.11}} & \meansd{38.98}{2.96} & \meansd{39.73}{2.91} \\
 & Coordinate-based cropping (ratio/flex) & \textbf{\meansd{68.17}{6.28}} & \meansd{17.74}{5.13} & \meansd{26.36}{6.05} & \textbf{\meansd{54.00}{6.98}} & \meansd{53.12}{9.12} & \textbf{\meansd{44.07}{3.06}} & \meansd{43.88}{3.03} \\
 & Semantic retrieval (PLIP) & \meansd{57.58}{6.44} & \meansd{24.79}{4.51} & \meansd{26.44}{5.24} & \meansd{50.00}{6.84} & \textbf{\meansd{56.25}{8.92}} & \meansd{42.80}{3.22} & \meansd{43.01}{2.95} \\
 & Semantic retrieval (CONCH) & \meansd{54.67}{6.13} & \textbf{\meansd{24.89}{5.69}} & \textbf{\meansd{35.15}{6.01}} & \textbf{\meansd{54.00}{6.90}} & \textbf{\meansd{56.25}{8.80}} & \textbf{\meansd{44.07}{3.12}} & \textbf{\meansd{44.99}{3.04}} \\
\cmidrule(lr){2-9}
\multirow{4}{*}{InternVL3-38B} & Coordinate-based cropping (original) & \meansd{18.33}{4.36} & \meansd{2.78}{2.75} & \meansd{10.00}{2.90} & \meansd{26.00}{6.37} & \meansd{28.12}{8.09} & \meansd{15.68}{2.37} & \meansd{17.05}{2.36} \\
 & Coordinate-based cropping (ratio/flex) & \meansd{18.50}{4.74} & \meansd{10.90}{4.17} & \meansd{9.09}{2.69} & \textbf{\meansd{44.00}{6.91}} & \textbf{\meansd{43.75}{8.72}} & \textbf{\meansd{22.88}{2.53}} & \textbf{\meansd{25.25}{2.52}} \\
 & Semantic retrieval (PLIP) & \meansd{18.50}{4.79} & \textbf{\meansd{11.11}{4.77}} & \meansd{6.21}{2.87} & \meansd{42.00}{6.81} & \meansd{31.25}{8.27} & \meansd{19.92}{2.47} & \meansd{21.81}{2.58} \\
 & Semantic retrieval (CONCH) & \textbf{\meansd{19.33}{5.02}} & \meansd{9.72}{4.72} & \textbf{\meansd{11.36}{3.30}} & \meansd{42.00}{6.83} & \meansd{25.00}{7.69} & \meansd{19.49}{2.48} & \meansd{21.48}{2.60} \\
\cmidrule(lr){2-9}
\multirow{4}{*}{Qwen3.5-9B} & Coordinate-based cropping (original) & \meansd{45.08}{6.96} & \meansd{13.78}{2.54} & \meansd{17.42}{5.14} & \meansd{38.00}{6.65} & \textbf{\meansd{65.62}{8.72}} & \meansd{33.47}{2.86} & \meansd{35.98}{2.81} \\
 & Coordinate-based cropping (ratio/flex) & \meansd{50.75}{7.04} & \textbf{\meansd{17.74}{5.09}} & \meansd{20.23}{5.14} & \textbf{\meansd{52.00}{7.07}} & \meansd{53.12}{8.96} & \textbf{\meansd{36.86}{2.96}} & \textbf{\meansd{38.77}{3.06}} \\
 & Semantic retrieval (PLIP) & \meansd{50.08}{7.32} & \meansd{15.17}{3.83} & \textbf{\meansd{22.73}{5.21}} & \meansd{38.00}{6.64} & \meansd{50.00}{8.87} & \meansd{33.47}{2.97} & \meansd{35.20}{2.96} \\
 & Semantic retrieval (CONCH) & \textbf{\meansd{51.75}{6.93}} & \meansd{13.68}{3.08} & \meansd{16.82}{4.93} & \meansd{44.00}{7.03} & \meansd{50.00}{8.98} & \meansd{34.32}{2.96} & \meansd{35.25}{2.85} \\
\cmidrule(lr){2-9}
\multirow{4}{*}{Qwen3.5-4B} & Coordinate-based cropping (original) & \meansd{42.00}{7.07} & \meansd{12.50}{5.06} & \meansd{22.80}{5.08} & \meansd{30.00}{6.45} & \meansd{53.12}{9.04} & \meansd{30.08}{2.88} & \meansd{32.09}{2.97} \\
 & Coordinate-based cropping (ratio/flex) & \meansd{40.33}{6.82} & \meansd{15.28}{5.31} & \meansd{22.80}{5.39} & \meansd{30.00}{6.46} & \meansd{43.75}{8.79} & \meansd{29.66}{3.00} & \meansd{30.43}{3.00} \\
 & Semantic retrieval (PLIP) & \meansd{52.83}{6.55} & \textbf{\meansd{23.40}{5.85}} & \textbf{\meansd{28.41}{5.49}} & \textbf{\meansd{40.00}{6.95}} & \meansd{50.00}{8.63} & \meansd{36.86}{2.99} & \meansd{38.93}{3.01} \\
 & Semantic retrieval (CONCH) & \textbf{\meansd{56.58}{7.02}} & \meansd{15.06}{4.16} & \meansd{26.29}{5.54} & \textbf{\meansd{40.00}{6.69}} & \textbf{\meansd{59.38}{8.74}} & \textbf{\meansd{37.71}{2.98}} & \textbf{\meansd{39.46}{3.04}} \\
\cmidrule(lr){2-9}
\multirow{4}{*}{MiMo-VL-7B-RL} & Coordinate-based cropping (original) & \meansd{21.00}{5.31} & \textbf{\meansd{24.89}{2.88}} & \meansd{10.15}{3.70} & \meansd{40.00}{6.63} & \meansd{43.75}{8.27} & \meansd{26.27}{2.75} & \meansd{27.96}{2.61} \\
 & Coordinate-based cropping (ratio/flex) & \meansd{19.33}{4.89} & \meansd{15.06}{4.92} & \meansd{7.58}{2.44} & \meansd{34.00}{6.39} & \meansd{43.75}{8.64} & \meansd{22.03}{2.64} & \meansd{23.94}{2.59} \\
 & Semantic retrieval (PLIP) & \meansd{13.92}{4.49} & \meansd{12.50}{4.33} & \meansd{8.71}{3.74} & \meansd{32.00}{6.72} & \meansd{34.38}{8.66} & \meansd{19.92}{2.44} & \meansd{20.30}{2.54} \\
 & Semantic retrieval (CONCH) & \textbf{\meansd{22.25}{5.63}} & \meansd{18.06}{4.30} & \textbf{\meansd{11.74}{3.62}} & \textbf{\meansd{42.00}{6.99}} & \textbf{\meansd{46.88}{8.67}} & \textbf{\meansd{27.54}{2.75}} & \textbf{\meansd{28.18}{2.74}} \\
\bottomrule
\end{tabular}
\end{adjustbox}
\end{table}

We examine how different coordinate representations affect the performance of coordinate-based cropping across MLLM backbones, alongside the choice of feature encoders for semantic retrieval. Table~\ref{tab:supp_table_mllm_interfaces} compares four evidence-acquisition settings across seven unadapted MLLM backbones.

\textit{Original} coordinate-based cropping predicts the top-left coordinate $(x,y)$ and crop size $(w,h)$ in absolute Level-0 pixels. The \textit{ratio/flex} variant instead predicts the crop center using normalized slide coordinates $(c_x/W,c_y/H)$, while retaining pixel-valued dimensions $(w,h)$. The executor converts these predictions to Level-0 coordinates and adjusts the crop to remain within slide boundaries. The semantic retrieval variants use CONCH or PLIP to rank candidate patches from natural-language evidence requests.

The ratio/flex cropping variant outperforms the original coordinate format on five of the seven backbones, suggesting that the effectiveness of coordinate-based navigation depends on the model's familiarity with different spatial representations. Across the four interfaces, CONCH achieves the highest Macro for five of the seven backbones. For Qwen3.5-9B and InternVL3-38B, ratio/flex cropping performs better, potentially reflecting backbone-dependent preferences for coordinate representations or limitations of matching textual evidence requests to a fixed patch pool. We adopt frozen CONCH for subsequent policy training, given its strong performance across backbones and support for natural-language evidence retrieval.

\begin{table}[tbp]
\centering
\small
\setlength{\tabcolsep}{3pt}
\caption{Retriever transfer for Qwen3.5-9B policies. STAGER policies are trained with CONCH retrieval and evaluated with CONCH or PLIP without additional training. Entries are original-sample scores
with bootstrap SD in parentheses (see
Sec.~\ref{sec:supp-dataset}). Bold marks the highest score in each column
within each test retriever, including ties.}
\label{tab:supp_table_tools}
\begin{adjustbox}{max width=\textwidth}
\begin{tabular}{@{}llrrrrrrr@{}}
\toprule
Training & Test tool & GTEx & PANDA & TCGA & SB-VQA & Exp-VQA & Micro & \textbf{Macro} \\
\midrule
\rowcolor[gray]{0.93}
\multicolumn{9}{@{}l}{\textit{CONCH evaluation}} \\
Untuned & CONCH & \meansd{51.75}{6.93} & \meansd{13.68}{3.08} & \meansd{16.82}{4.93} & \meansd{44.00}{7.03} & \meansd{50.00}{8.98} & \meansd{34.32}{2.96} & \meansd{35.25}{2.85} \\
\textbf{\method{} (SFT)} & CONCH & \meansd{58.00}{6.34} & \meansd{16.67}{3.33} & \meansd{28.48}{6.02} & \textbf{\meansd{50.00}{7.16}} & \textbf{\meansd{56.25}{8.53}} & \meansd{42.37}{3.15} & \meansd{41.88}{2.96} \\
\textbf{\method{} (SFT + GRPO)} & CONCH & \textbf{\meansd{63.83}{6.19}} & \textbf{\meansd{20.73}{4.59}} & \textbf{\meansd{33.03}{5.70}} & \textbf{\meansd{50.00}{7.11}} & \textbf{\meansd{56.25}{8.53}} & \textbf{\meansd{45.76}{3.16}} & \textbf{\meansd{44.77}{2.96}} \\
\rowcolor[gray]{0.93}
\multicolumn{9}{@{}l}{\textit{PLIP evaluation}} \\
Untuned & PLIP & \meansd{50.08}{7.32} & \meansd{15.17}{3.83} & \meansd{22.73}{5.21} & \meansd{38.00}{6.64} & \meansd{50.00}{8.87} & \meansd{33.47}{2.97} & \meansd{35.20}{2.96} \\
\textbf{\method{} (SFT)} & PLIP & \meansd{55.50}{6.18} & \textbf{\meansd{20.62}{3.71}} & \textbf{\meansd{36.59}{6.03}} & \textbf{\meansd{48.00}{6.95}} & \textbf{\meansd{53.12}{9.09}} & \textbf{\meansd{44.92}{3.11}} & \textbf{\meansd{42.77}{2.93}} \\
\textbf{\method{} (SFT + GRPO)} & PLIP & \textbf{\meansd{60.50}{6.62}} & \meansd{18.06}{4.53} & \meansd{31.14}{5.64} & \meansd{46.00}{6.98} & \textbf{\meansd{53.12}{8.88}} & \meansd{42.37}{3.10} & \meansd{41.76}{2.97} \\
\bottomrule
\end{tabular}
\end{adjustbox}
\end{table}

\begin{table}[tbp]
\centering
\small
\caption{External-cohort accuracy (\%) on SlideBench-VQA-CPTAC \citep{chen2026slidechat} using Qwen3.5-9B reference checkpoints and frozen CONCH. Overall additionally shows
the cluster-bootstrap SD in parentheses; per-group columns are original-sample accuracy only.
Bold marks the highest value in each column, including ties.}
\label{tab:supp_table_cptac}
\begin{adjustbox}{max width=\textwidth}
\begin{tabular}{@{}lrrrrr@{}}
\toprule
Method & CM & LSCC & LUAD & UCEC & \textbf{Overall} \\
\midrule
\rowcolor[gray]{0.93}
\multicolumn{6}{@{}l}{\textit{Qwen3.5-9B with CONCH retrieval}} \\
Untuned & \textbf{21.67} & 36.67 & 31.67 & 38.33 & \meansd{32.08}{3.47} \\
\midrule
\textbf{\method{} (SFT)} & 18.33 & \textbf{46.67} & 40.00 & \textbf{45.00} & \textbf{\meansd{37.50}{3.36}} \\
\textbf{\method{} (SFT + GRPO)} & \textbf{21.67} & 43.33 & \textbf{45.00} & 38.33 & \meansd{37.08}{3.48} \\
\bottomrule
\end{tabular}
\end{adjustbox}
\end{table}

\subsection{Transfer across retrievers (CONCH to PLIP)}
\label{sec:supp-retriever-transfer}

To assess the transferability of learned interaction policies across retrieval tools, we evaluate the Qwen3.5-9B policies with PLIP replacing CONCH at inference, without additional training. Table~\ref{tab:supp_table_tools} provides the task-wise results under both retrievers, together with bootstrap uncertainty estimates.

\subsection{External cohort evaluation (CPTAC)}
\label{sec:supp-cptac}

To assess generalization beyond the training dataset, we evaluate the trained policies on SlideBench-VQA-CPTAC \citep{chen2026slidechat}, comprising 240 four-choice
histological subtype questions across four cancer
groups: cutaneous melanoma (CM), lung squamous cell
carcinoma (LSCC), lung adenocarcinoma (LUAD), and
uterine corpus endometrial carcinoma (UCEC), with
60 questions per group. We compare the untuned
Qwen3.5-9B, STAGER (SFT), and STAGER (SFT + GRPO)
using the reference checkpoints without additional
training. All policies use the same frozen CONCH
retrieval cache and a 20-turn interaction limit. CPTAC slide identifiers
and filename stems have no matches in the
698-question training pool.

To account for multiple slides from the same case,
we estimate uncertainty using 1,000 cluster-bootstrap
replicates (seed 42) over 129 case prefixes
(24 CM, 46 LSCC, 24 LUAD, and 35 UCEC).
In each replicate, we sample cases with replacement from all 129 cases and include all slides associated with each sampled case. Table~\ref{tab:supp_table_cptac} reports per-group and overall accuracy, with cluster-bootstrap SD for the overall results.

\section{Additional Interaction Behavior Analysis}
\label{sec:supp-partD}

\subsection{Aggregate behavior statistics}
\label{sec:supp-aggregate-behavior}

\begin{table}[tbp]
\centering
\small
\setlength{\tabcolsep}{3pt}
\caption{Adaptive rollout behavior for Qwen3.5-9B policies. Macro reports original-sample scores over all 236 questions; the remaining statistics summarize 231 shared non-empty trajectories. Repeat reasoning denotes the proportion of trajectories containing duplicate normalized reasoning texts across turns, while Repeat evidence applies the same criterion to evidence requests (evidence\_need) in retrieval turns only.
Bold marks the minimum for trajectory-length and repetition metrics and the maximum for answer-emission and accuracy metrics.}
\label{tab:table_trajectory_behavior}
\begin{adjustbox}{max width=\textwidth}
\begin{tabular}{@{}lrrrrrrrr@{}}
\toprule
Policy & \shortstack{Mean\\turns} & Median & \shortstack{Answer\\emitted} & Answer $\leq3$ &
\shortstack{Hit 20\\turns} & \shortstack{Repeat\\reasoning} & \shortstack{Repeat\\evidence} & \textbf{Macro} \\
\midrule
Untuned 9B & 13.18 & 19 & 87.01\% & 19.05\% & 41.99\% & 76.62\% & 79.65\% & 35.25 \\
\textbf{\method{} (SFT)} & \textbf{9.20} & \textbf{6} & 99.13\% & \textbf{40.69\%} & \textbf{27.27\%} & \textbf{54.55\%} & \textbf{59.74\%} & 41.88 \\
\textbf{\method{} (SFT + GRPO)} & 9.83 & \textbf{6} & \textbf{99.57\%} & 36.80\% & 32.47\% & 57.58\% & 62.77\% & \textbf{44.77} \\
\bottomrule
\end{tabular}
\end{adjustbox}
\end{table}

Table~\ref{tab:table_trajectory_behavior} summarizes the adaptive
rollout behavior of the reference Qwen3.5-9B policies.
Compared with the untuned policy, SS-SFT reduces mean
trajectory length from 13.18 to 9.20 turns and the
proportion of trajectories with repeated evidence requests
from 79.65\% to 59.74\%, while increasing the
answer-emission rate from 87.01\% to 99.13\%.
Subsequent GRPO further improves Macro from 41.88\%
to 44.77\%, despite slightly longer trajectories and
more frequent repetition than SS-SFT. These results
suggest that performance improvements do not necessarily
arise from shorter or less repetitive exploration.

\subsection{Trajectory-level analysis across backbones and seeds}

For each backbone and seed, we compute retrieval persistence over the same 236 evaluation cases. Let $r_i$ denote the number of evidence requests for case $i$. The retrieval persistence curve is defined as
\begin{equation}
    \hat{S}(k) =
    \frac{100}{N}\sum_{i=1}^{N}\mathbb{I}[r_i \geq k],
    \qquad N=236.
\end{equation}
Cases with zero requests or failed rollouts remain in the denominator.

\begin{figure}[tbp]
    \centering
    \includegraphics[width=\textwidth]{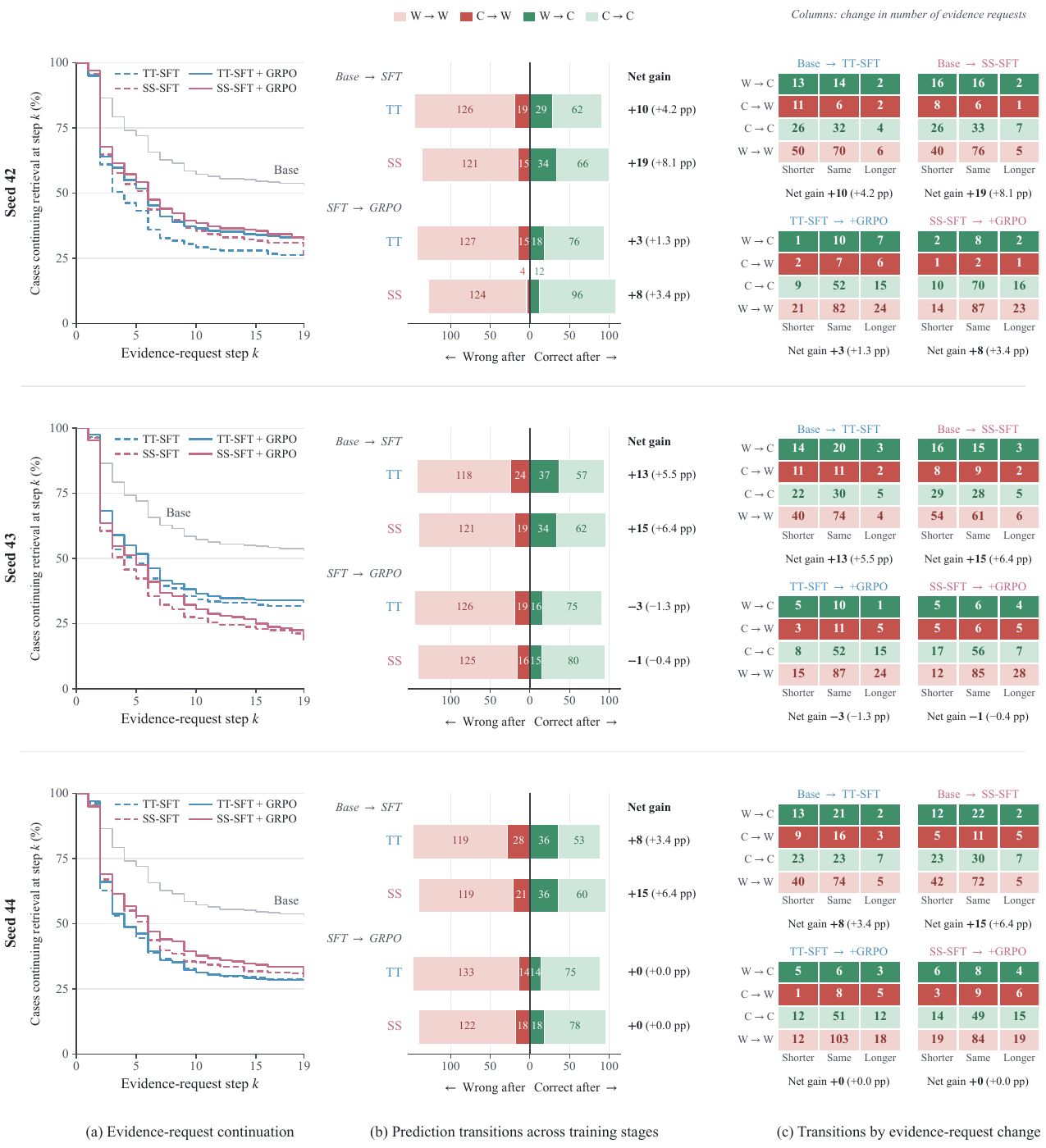}
    \caption{Seed-wise evidence-seeking behavior and paired correctness transitions for Qwen3.5-9B (rows: seeds 42, 43, and 44; 236 paired cases each). (a) Retrieval persistence, measured as the fraction of cases with at least $k$ evidence requests. (b) Correctness transitions across training stages; bars right of zero indicate correct predictions after each stage, and the right column reports the net gain in correct cases (and accuracy, pp). (c) Correctness transitions grouped by changes in evidence-request counts (Shorter/Same/Longer), with cells reporting case counts. W and C denote wrong and correct predictions.}
    \label{fig:supp-seed-retrieval-outcomes-9b}
\end{figure}

\begin{figure}[tbp]
    \centering
    \includegraphics[width=\textwidth]{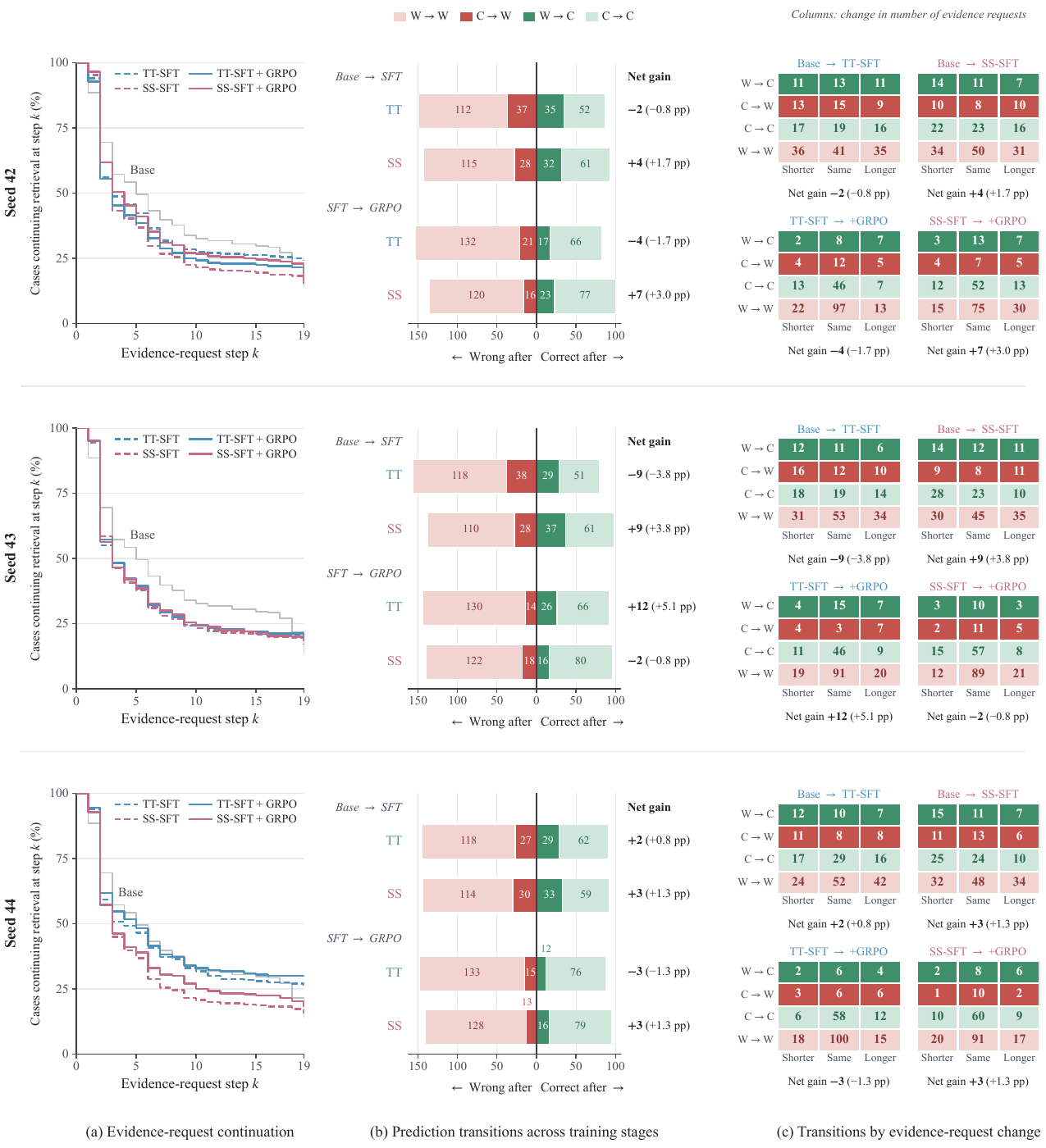}
    \caption{Seed-wise evidence-seeking behavior and paired correctness transitions for Qwen3.5-4B (rows: seeds 42, 43, and 44; 236 paired cases each). Panels (a)--(c) follow the same arrangement as Fig.~\ref{fig:supp-seed-retrieval-outcomes-9b}.}
    \label{fig:supp-seed-retrieval-outcomes-4b}
\end{figure}

For each training transition (untuned to SFT and SFT to GRPO), we compute the change in evidence requests for each paired case, $\Delta r_i = r_i^{\mathrm{later}} - r_i^{\mathrm{earlier}}$. Shorter, Same, and Longer correspond to negative, zero, and positive $\Delta r_i$, respectively. Panel (c) of Figs.~\ref{fig:supp-seed-retrieval-outcomes-9b} and~\ref{fig:supp-seed-retrieval-outcomes-4b} further breaks down correctness transitions by these retrieval-length changes.

Across all six backbone--seed comparisons, SS-SFT achieves higher Micro accuracy than TT-SFT, and SS-initialized policies maintain this advantage after GRPO. Relative to the untuned policies, SS-SFT yields 206 wrong-to-correct transitions and 141 correct-to-wrong transitions, compared with 195 and 173 for TT-SFT, respectively. The resulting net gain is substantially larger for SS-SFT (+65 vs. +22), primarily reflecting fewer regressions on previously correct predictions rather than substantially more error corrections.

The retrieval-length breakdown in panel (c) further shows that SS-SFT achieves larger net gains when evidence requests decrease (+36 vs. +4 for TT-SFT) or remain unchanged (+32 vs. +21). These findings suggest that SS supervision improves evidence-conditioned decision-making beyond simply shortening their interaction trajectories.

\clearpage

\end{document}